%% file: main.tex
\documentclass[10pt,twocolumn,letterpaper]{article}
\usepackage[pagenumbers]{cvpr}
\input{preamble}
\definecolor{cvprblue}{rgb}{0.21,0.49,0.74}
\usepackage[breaklinks,colorlinks,allcolors=cvprblue]{hyperref}
\hypersetup{pdftitle={Look Where, Not Again: What Test-Time Zoom Buys Multimodal Models and Zoom Agents},pdfauthor={Aizan Zafar, Rizwan Qureshi, Amgad Muneer, Sadam Al-Azani, Jia Wu}}
\title{Look Where, Not Again: What Test-Time Zoom Buys Multimodal Models and Zoom Agents}
\author{Aizan Zafar$^{1}$ \quad Rizwan Qureshi$^{2}$ \quad Amgad Muneer$^{3}$ \quad Sadam Al-Azani$^{4}$ \quad Jia Wu$^{3}$\\[4pt]
\small $^{1}$Independent Researcher, India\\
\small $^{2}$Massachusetts General Hospital, USA\\
\small $^{3}$The University of Texas MD Anderson Cancer Center, USA\\
\small $^{4}$King Fahd University of Petroleum and Minerals, Saudi Arabia}
\begin{document}
\maketitle

\input{sec/0_abstract}

\input{sec/1_intro}

\input{sec/2_related}

\input{sec/3_method}
\input{sec/4_setup}
\input{sec/5_results_reviewed}

\input{sec/6_discussion}

\input{sec/7_llm_statement}
{\small\bibliographystyle{ieeenat_fullname}\bibliography{main}}
\clearpage
\maketitlesupplementary
\setcounter{section}{0}
\setcounter{subsection}{0}
\setcounter{figure}{0}
\setcounter{table}{0}
\setcounter{equation}{0}
\renewcommand{\thesection}{S\arabic{section}}
\renewcommand{\thefigure}{S\arabic{figure}}
\renewcommand{\thetable}{S\arabic{table}}
\renewcommand{\theequation}{S\arabic{equation}}
\renewcommand{\theHsection}{supp.\arabic{section}}
\renewcommand{\theHfigure}{supp.\arabic{figure}}
\renewcommand{\theHtable}{supp.\arabic{table}}
\renewcommand{\theHequation}{supp.\arabic{equation}}
\input{sec/S_supplement_reviewed}
\end{document}

%% file: preamble.tex
\newcommand{\vstar}{V$^*$\xspace}
\newcommand{\ci}[2]{[#1,\,#2]}

%% file: sec/0_abstract.tex
\begin{abstract}
Test-time zoom is widely used to recover small visual details, yet its benefit conflates looking again, increasing resolution, selecting a region, and, within tool-using agents, deciding when to stop.
We disentangle these mechanisms using token-matched second-look, random-crop, gold-region, same-region/no-added-detail, and selector controls across four multimodal language models (MLLMs) and up to five benchmarks.
For base MLLMs, \emph{where} to look matters more than additional pixels: on \vstar, presenting the correct region without added detail recovers 86--98\% of the gold-crop gain across all four models.
Higher-resolution evidence primarily helps when the full image is heavily downscaled, as in HR-Bench; simply showing the original image again yields no consistent benefit.
We then probe three released zoom agents by randomizing tool-return content within their official inference loops and measuring the next-step decision to answer or continue searching.
Unmodified rather than randomized returns increase Mini-o3's probability of answering next by 22--58 percentage points across five benchmarks, versus 3--5 for Pixel Reasoner and no detectable change for DeepEyes.
On \vstar, random returns reduce Mini-o3's official accuracy by 35 points, largely through non-completion rather than lower forced-answer accuracy.
These results distinguish \emph{region selection} from \emph{added detail} in base MLLMs and \emph{evidence-gated stopping} from \emph{evidence-blind search} in zoom agents.
We give an exact accounting of stopping and answer correctness and recommend reporting both.
\end{abstract}

%% file: sec/1_intro.tex
\section{Introduction}
\label{sec:intro}

\begin{figure*}[t]
\centering
\includegraphics[width=0.92\linewidth]{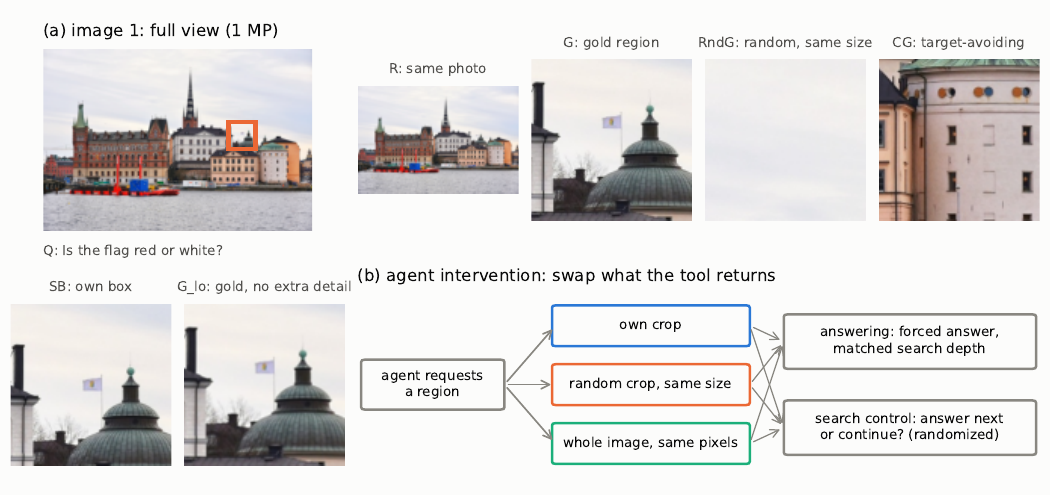}
\caption{\textbf{Disentangling test-time zoom.}
\textbf{(a)} Base-model controls on a \vstar{} example.
The first image is always the full view; the second is
the same image (R), gold region (G), size-matched random
region (RndG), target-avoiding region (CG), model's
predicted box (SB), or G$_{\mathrm{lo}}$: gold, no extra detail.
\textbf{(b)} For zoom agents, we preserve the official
inference loop and intervene only on the returned image.
We separately evaluate forced-answer sensitivity at
matched search depth and the next decision to answer
or continue searching.}
\label{fig:overview}
\end{figure*}

Multimodal large language models (MLLMs) often miss small
details in high-resolution images, especially when images
are downscaled to fit visual-token budgets
~\cite{wu2024v,wang2025divide}.
To address this, training-free methods select regions
using attention~\cite{khayatkhoei2025mllms,liu2025hide}
or tree search~\cite{shen2025zoomeye, fan2025test}, while
RL-trained agents learn to zoom during reasoning
~\cite{zheng2026deepeyes,lai2026mini,
su2026pixel,zhang2025adaptive}.

Yet similar zoom behavior can hide very different
mechanisms. On TextVQA~\cite{singh2019towards},
Mini-o3~\cite{lai2026mini} and Pixel
Reasoner~\cite{su2026pixel} make nearly the same
number of zoom calls (0.92 vs.\ 0.91 per question)
and achieve comparable accuracy (83.3\% vs.\ 86.8\%).
Replacing their tool returns with size-matched random
crops, however, reduces accuracy by 9.7 and 0.1
percentage points, respectively. For Mini-o3,
7.6 of the 9.7-point loss comes from unfinished
searches rather than incorrect final answers.
Neither accuracy nor tool-call frequency alone
reveals this difference (\cref{sec:agents}).

Zooming can help by directing attention to a region,
revealing finer detail, or simply presenting another
view. For agents, the returned image may also determine
whether they answer or keep searching. Prior studies
have examined reliance on visual evidence
~\cite{zhao2026learning,shao2026thinking},
the necessity of visual calls~\cite{peng2026should},
and intrinsic versus tool-induced gains
~\cite{ma2026does}. Wang et al.\
~\cite{wang2026illusion} further study answer
preferences, trajectory corruption, and search-budget
exhaustion. What remains less directly measured is
how the content of a single returned view changes
the agent's immediate decision to answer or continue.
We investigate this through controlled crop
comparisons and randomized tool returns, separating
region selection, added detail, answer sensitivity,
and stopping behavior.

\textbf{Organizing lens.}
Zooming provides two kinds of information:
\emph{location} (where to look) and \emph{detail}
(what becomes visible at higher resolution).
Both can affect the answer and, for zoom agents,
whether to continue searching. We separate location
from detail using token-matched controls and probe
agent stopping decisions by randomizing tool returns.
These are complementary interventions, not a single
factorial design.

\textbf{Findings.}
(1)~\emph{Location matters more than detail.}
On \vstar, showing the correct region without
additional detail recovers 86--98\% of the gold-crop
gain across four MLLMs. Added detail matters more
when the full image is heavily downscaled, as in
HR-Bench (\cref{sec:region}).
(2)~\emph{Another view is not always helpful.}
On VizWiz~\cite{gurari2018vizwiz}, additional views
provide no consistent accuracy gain, even with
the gold region (\cref{sec:natural}).
(3)~\emph{Complex selection is not always better.}
Under matched evaluation settings, HiDe
~\cite{liu2025hide} shows no statistically detectable
advantage over the model's own predicted box
(\cref{sec:selectors}).
(4)~\emph{Agents use returned evidence differently.}
Forced-answer accuracy is largely insensitive to
crop content, except for Mini-o3 on HR-Bench-8K.
Yet the immediate answer-or-continue decision is
strongly sensitive in Mini-o3, weakly sensitive in
Pixel Reasoner, and shows no detectable change
in DeepEyes (\cref{sec:agents}).

\begin{table}[t]
\centering
\scriptsize
\setlength{\tabcolsep}{2.5pt}
\caption{\textbf{What final accuracy cannot distinguish.}
Each row identifies an ambiguity in aggregate accuracy
and the corresponding evidence from our controlled
evaluations. Accuracy differences are in percentage
points (pp); n.s.\ denotes a statistically
nonsignificant effect.}
\label{tab:misattrib}
\begin{tabular}{p{0.34\linewidth}p{0.58\linewidth}}
\toprule
\textbf{Question} &
\textbf{Evidence from our controls} \\
\midrule

Region selection or added detail? &
On \vstar, the correct region without added
detail recovers 86--98\% of the gold-crop
gain. On HR-Bench, added detail helps
more at the model-selected region than
at random regions (\cref{sec:region}). \\

\addlinespace

Does a selector beat random cropping? &
ViCrop~\cite{khayatkhoei2025mllms}:
plain-crop gains over size-matched random
crops are $-0.2$ and $+0.1$ pp on
HR-Bench-4K and 8K, respectively
(\cref{sec:selectors}). \\

\addlinespace

Does the benefit survive protocol alignment? &
HiDe~\cite{liu2025hide}:
background-removal gains are $+5.8$ pp
under native settings and $+2.6$ pp
(n.s.) under our aligned protocol
(\cref{sec:selectors}). \\

\addlinespace

Does attention-based selection beat self-box? &
Aligned HiDe vs.\ the model's predicted
box: $-0.5$ pp \ci{$-$6.8}{5.8};
no statistically detectable advantage
(\cref{sec:selectors}). \\

\addlinespace

Does a second look help? &
On VizWiz~\cite{gurari2018vizwiz}, repeating the full image
reduces accuracy by 2.7--8.5 pp
across the evaluated models
(\cref{sec:natural}). \\

\addlinespace

Do similar call rates imply similar robustness? &
On TextVQA~\cite{singh2019towards}, random returns reduce
accuracy by 9.7 pp for Mini-o3 and
0.1 pp for Pixel Reasoner; most of
Mini-o3's loss arises from non-completion
(\cref{sec:agents}). \\

\bottomrule
\end{tabular}
\end{table}

\paragraph{Contributions.}
\begin{itemize}
\item \textbf{Zoom decomposition.}
A token-matched evaluation across four MLLMs and five benchmarks separating second-look, resolution, localization, and added-detail effects, with gold, self-box, and published-selector controls.

\item \textbf{Agent diagnostics.}
An exact accounting of official accuracy into forced-answer and non-completion components, together with randomized next-step stopping and matched-depth answer sensitivity.

\item \textbf{Cross-agent evaluation and reporting.}
An evaluation of Mini-o3, Pixel Reasoner, and DeepEyes under their official loops, revealing distinct evidence-dependent stopping behaviors, and a compact reporting protocol.
\end{itemize}

%% file: sec/2_related.tex
\section{Related work}
\label{sec:related}

\textbf{High-resolution perception and training-free zoom.}
\vstar~\cite{wu2024v} and HR-Bench~\cite{wang2025divide}
expose failures in recognizing fine details in large images.
ViCrop~\cite{khayatkhoei2025mllms} uses attention and
gradients to select regions, ZoomEye~\cite{shen2025zoomeye}
uses tree search, and HiDe~\cite{liu2025hide} shows that
removing distracting backgrounds can improve perception.
We distinguish localization from added visual detail using
token-matched, same-region controls and compare ViCrop
and HiDe with size-matched random crops.

\textbf{Thinking with images.}
DeepEyes~\cite{zheng2026deepeyes}, Pixel
Reasoner~\cite{su2026pixel}, Mini-o3~\cite{lai2026mini},
and Chain-of-Focus~\cite{zhang2025adaptive} learn to
invoke crop tools during reasoning. Related methods
discourage unnecessary calls~\cite{sathish2026eliciting}
or improve zoom efficiency through contrastive
training~\cite{helm2026learning}. Tool-use studies
also show that more calls do not necessarily improve
accuracy~\cite{kim2026diversity}. We evaluate released
agents without retraining.

\textbf{What do zoom tools contribute?}
MED~\cite{ma2026does} separates intrinsic and tool-induced
accuracy changes across RL checkpoints.
LFPC~\cite{zhao2026learning} finds that replacing crops
with noise or ground-truth regions often changes answers
little, while CounterCredit~\cite{peng2026should} measures
answer sensitivity to controlled tool returns.
CauAudit~\cite{wang2026illusion} studies trajectory
corruption, budget exhaustion, and forced answering.
Other work questions whether returned pixels or visual
reasoning traces influence predictions
~\cite{shao2026thinking,liu2025faithfulness}.
Building on these audits, we measure how randomized
tool returns change the agent's immediate decision
to answer or continue, separate this from matched-depth
answer sensitivity, and account for non-completion
in official accuracy.

%% file: sec/3_method.tex
\section{Method}
\label{sec:method}

\subsection{Control ladder for base models}
\label{sec:ladder}

As shown in \cref{fig:overview}, the first image is
always the full photograph, downscaled to at most
1.0\,MP (patch-aligned). Each two-image condition adds
a second view with a 0.4\,MP budget and the same prompt:
``The first image is the full photo. The second image
is an additional view taken from the same photo.''

We compare the following arms:
\textbf{A0}, no second image;
\textbf{R}, the full image repeated;
\textbf{G}, the union of gold boxes padded by 20\%;
\textbf{RndG}, a uniformly random crop matching G's size;
\textbf{CG}, a crop matching G's size but avoiding the target;
\textbf{SB}, the model's predicted box;
\textbf{RndSB}, a random crop matching SB's size; and
\textbf{X/RndX}, a published selector's crop and its
random relocation.

Random controls preserve each selector's crop geometry,
allowing within-selector comparisons. Crops from different
selectors are not necessarily geometry-matched.
Visual tokens are matched within the two-image arms of
each model and under the common protocol in
\cref{sec:selectors}, but not between A0 and the
two-image arms. Gold-dependent controls require target
annotations; HR-Bench lacks gold boxes, so target overlap
in random crops cannot be ruled out.

Let $A(X)$ denote accuracy under arm $X$.
We report paired accuracy differences, in percentage
points: second look $A(R)-A(A0)$; random crop versus
repeat $A(\mathrm{RndG})-A(R)$; and region selection
$A(G)-A(\mathrm{RndG})$ or
$A(SB)-A(\mathrm{RndSB})$.
The random-crop contrast changes both detail and
spatial content; the controls below separate them.

\textbf{Region versus added detail.}
Native-resolution crops $X$ (gold, self-box, or a
published selector) and $\mathrm{Rnd}X$ differ in
location but may also contain different visual detail.
Their low-detail counterparts, $X_{\mathrm{lo}}$ and
$\mathrm{Rnd}X_{\mathrm{lo}}$, are extracted from the
downscaled first image and shown with the same visual-token
budget. We define
\begin{equation}
\begin{aligned}
\Delta_{\mathrm{region}}
  &= A(X_{\mathrm{lo}})
   - A(\mathrm{Rnd}X_{\mathrm{lo}}),\\
\Delta_{\mathrm{detail}}
  &= A(X)-A(X_{\mathrm{lo}}),\\
\Delta_{\mathrm{rnd\text{-}detail}}
  &= A(\mathrm{Rnd}X)
   - A(\mathrm{Rnd}X_{\mathrm{lo}}).
\end{aligned}
\label{eq:region-detail}
\end{equation}

\subsection{Agent interventions}
\label{sec:agentint}

We retain each released agent's official inference
loop, including prompts, decoding, coordinates,
image limits, and turn limits. We intervene only
on the returned image: \textbf{own} provides the
requested crop, while \textbf{rnd} returns a
same-geometry crop sampled uniformly from valid
locations in the original image.

Random placement is seeded by item, arm, and call index
and does not depend on image content; the crop may
still contain the target. Subsequent requests and
stopping decisions remain adaptive to earlier returns.
Whole-image returns are used only in auxiliary
stopping checks, not the primary comparison.

\subsection{Diagnostics of returned evidence}
\label{sec:diag}

For item $i$ and return rule
$c\in\{\mathrm{own},\mathrm{rnd}\}$,
let $C_i(c)$ indicate completion within the official
limits and $Y_i(c)$ indicate official correctness,
set to zero for unfinished runs. To obtain forced
correctness $Y_i^f(c)$, we give unfinished runs one
additional answer turn with the answer tag pre-filled;
completed runs retain their official outcome.

\textbf{Exact accounting.}
Let $\mathrm{Acc}(c)=\mathbb{E}[Y(c)]$ and
$\mathrm{Acc}^f(c)=\mathbb{E}[Y^f(c)]$.
Define the non-completion loss as
\[
\mathrm{NCL}(c)
=\mathrm{Acc}^f(c)-\mathrm{Acc}(c).
\]
Then
\begin{equation}
\label{eq:e3}
\Delta\mathrm{Acc}
=\Delta\mathrm{Acc}^f-\Delta\mathrm{NCL},
\end{equation}
where $\Delta Q=Q(\mathrm{rnd})-Q(\mathrm{own})$.
Equivalently,
$\mathrm{NCL}(c)=P(C(c)=0)
P(Y^f(c)=1\mid C(c)=0)$.
The identity holds item-wise before averaging.
It is an exact accounting identity, not a causal
decomposition: forced answers require an additional
intervention.

\textbf{Counterfactual diagnostics.}
The following contrasts concern different populations
and are not additive:

\begin{itemize}
\item \emph{Tool-availability effect (TAE):}
$\mathrm{Acc}(\mathrm{own})-\mathrm{Acc}(A0)$,
comparing tool-enabled and tool-free agent protocols.
Here A0 is the agent's tool-free protocol, not the
base-model arm. This is analogous to MED's
single-checkpoint gap~\cite{ma2026does}.

\item \emph{Answer sensitivity (AS):}
$\mathbb{E}[Y_i^f(\mathrm{rnd};d_i)]
-\mathbb{E}[Y_i^f(\mathrm{own};d_i)]$,
comparing forced correctness after the same return
depth $d_i$, defined by the own-crop run.

\item \emph{Stopping sensitivity (TS):}
the requested-minus-randomized probability of
answering immediately after the first return,
among items with at least one return in both arms.
Because the first request precedes the intervention,
TS probes the next decision after the returned view.
However, first requests match across arms for
81--100\% of items because of decoding
nondeterminism; TS is therefore not a perfectly
fixed-request comparison.
\end{itemize}

For benchmarks with gold regions, we further compare
next-turn answering after random returns containing
at least 50\% of the gold union versus returns
missing the target. For each requested crop geometry,
we estimate target-inclusion propensity using
400 simulated uniform placements without model
evaluation. We stratify propensities into terciles,
exclude partial overlaps, and retain strata in which
both outcomes are possible. This is a conditional comparison of  random views containing and missing targets, not an isolated causal
effect of the presence of the target or of self-selected crops.
Completion and TS use unforced trajectories;
only $\mathrm{Acc}^f$, NCL, and AS depend on the
forced-answer procedure.

\subsection{Statistics}

Accuracy differences are paired when both arms
evaluate the same items. The target-containing
versus target-missing comparison uses different
observed placement groups.

We compute 95\% confidence intervals from
10{,}000 image-clustered bootstrap resamples
(seed 20261022) and apply Holm correction across
registered agent hypothesis tests. Random controls
use one seeded placement per item for base models
or per call for agents. Thus, the intervals capture
variation across images under these placements,
not stability across independent placement seeds.

The analysis plan was frozen before evaluating
outcomes. Subsequent extensions were dated and
registered separately; exploratory analyses are
identified as such.

%% file: sec/4_setup.tex
\section{Setup}
\label{sec:setup}
\textbf{Base models:} Qwen2.5-VL-7B~\cite{bai2025qwen25vltechnicalreport}, InternVL3-9B~\cite{zhu2025internvl3} and Qwen3-VL-8B~\cite{bai2025qwen3} on all five benchmarks; Gemma~4 12B-it~\cite{team2026gemma} (thinking off, 560-token visual budget per image) on \vstar, TextVQA and fixed 300-item subsets of HR-4K, HR-8K and VizWiz.
\textbf{Agents:} Mini-o3~\cite{lai2026mini}, Pixel Reasoner~\cite{su2026pixel} and DeepEyes~\cite{zheng2026deepeyes}, all 7B and built on Qwen2.5-VL. 
\textbf{Selectors:} ViCrop (plain and tiled) and HiDe (official code), on Qwen2.5-VL. 
\textbf{Benchmarks:} \vstar (191 items, gold boxes); HR-Bench 4K and 8K (800 each, no gold boxes; HR-4K-300 is a fixed random subset); TextVQA val (1{,}000 items whose answer maps to unique TextOCR boxes~\cite{singh2019towards,singh2021textocr}); VizWiz-VQA-Grounding (816 items with compact single-region masks~\cite{chen2022grounding}). 
Multiple-choice options are shuffled per item. \textbf{Decoding:} greedy; agents use their official settings, and Mini-o3 is also run at its official sampling temperature as a robustness check.

%% file: sec/5_results_reviewed.tex
\section{Results}
\label{sec:results}

\begin{table}[t]
\centering\scriptsize\setlength{\tabcolsep}{3pt}
\caption{Ladder effects in points (paired; bold: 95\% CI excludes 0). $^\S$Gemma~4 uses 300-item subsets for
HR-Bench and VizWiz.}
\label{tab:ladder}
\resizebox{\linewidth}{!}{\input{tables/table1_ladder}}
\end{table}

\subsection{The gain requires the right region}
\label{sec:region}
\textbf{Gold region.} On \vstar, G$-$RndG is $+24.1$~\ci{17.3}{30.9}, $+29.3$~\ci{22.5}{36.1}, $+27.2$
\ci{20.4}{34.0} and $+43.5$~\ci{36.1}{50.8} (Qwen2.5-VL, InternVL3, Qwen3-VL, Gemma~4; \cref{tab:ladder}). Gemma~4, with its fixed $\sim$530-token view, shows the largest region effect. \textbf{Own box.} SB$-$RndSB is $+6.6$ to
$+12.4$ on HR-4K and $+7.1$ to $+17.0$ on HR-8K, all CIs excluding 0. \textbf{Second looks and resolution.} The same
photo again is n.s.\ on the high-resolution benchmarks except for Qwen3-VL ($-2.9$, $-4.2$). On \vstar, the random-crop versus repeated-view contrast ranges from $-3.1$ to $+2.1$ points.

\begin{table}[t]
\centering\scriptsize\setlength{\tabcolsep}{2.5pt}
\caption{Region vs.\ added detail at matched tokens. ``Region, no added detail'' $=X_\text{lo}-$Rnd$X_\text{lo}$;
``added detail'' $=X-X_\text{lo}$. Downscale is the median area ratio of the original to the full view.}
\label{tab:detail}
\resizebox{\linewidth}{!}{\input{tables/table5_region_vs_detail}}
\end{table}

\begin{figure*}[t]
\centering
\includegraphics[width=0.92\linewidth]{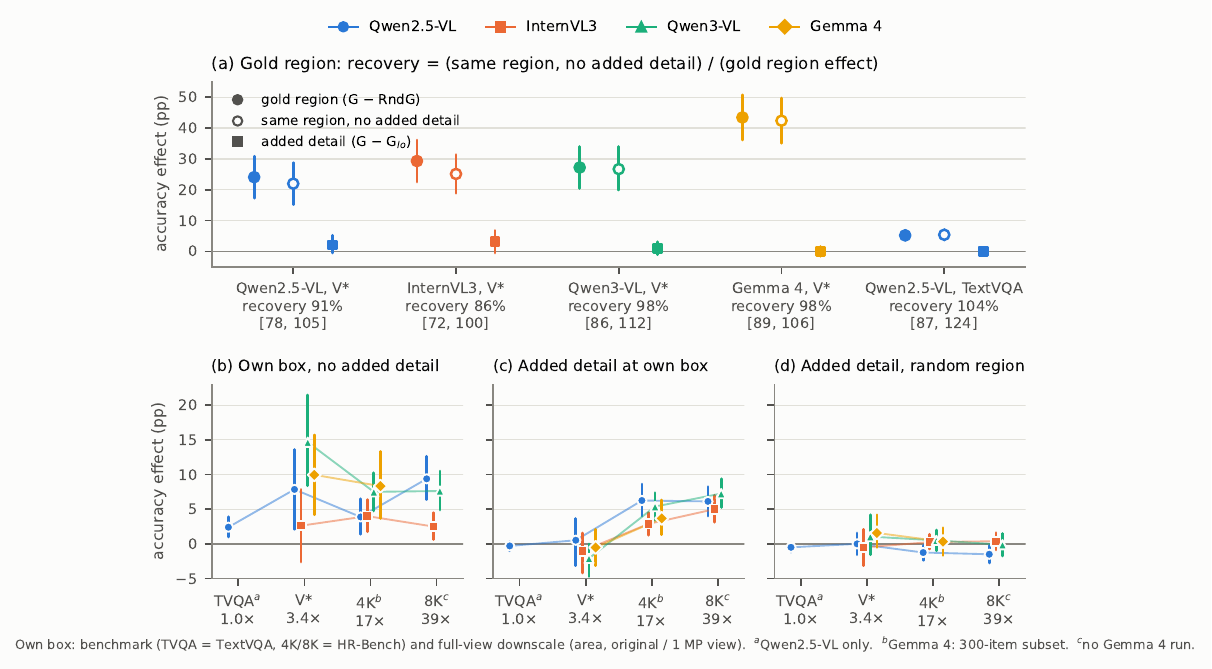}
\caption{\textbf{Where vs.\ how sharp}, at matched tokens, 95\% image-clustered CIs. \textbf{(a)} Gold region:
the full effect G$-$RndG, the same region without added detail G$_\text{lo}-$RndG$_\text{lo}$, and the added detail
G$-$G$_\text{lo}$, with the recovery share (ratio of the first two) and its CI. \textbf{(b--d)} The model's own box,
by benchmark and full-view downscale: (b) the region without added detail, (c) added detail at the box, (d) added
detail at a random region of the same size. TextVQA self-box: Qwen2.5-VL only; Gemma~4 HR-4K: 300-item subset; no
Gemma~4 HR-8K detail-arm evaluation.}
\label{fig:detail}
\end{figure*}

\textbf{Region vs.\ added detail (\cref{fig:detail,tab:detail}).} On \vstar (full view downscaled $3.4\times$ in area), the gold
region without any added detail gives $+22.0$, $+25.1$, $+26.7$ and $+42.4$, while added detail at the region gives
$+2.1$, $+3.1$, $+1.1$ and $0.0$, none significant. The recovery share is 91\% \ci{78}{105}, 86\% \ci{72}{100}, 98\%
\ci{86}{112} and 98\% \ci{89}{106}. On HR-Bench 4K, added detail at the model's own box matters ($+6.2$,
$+2.9$, $+5.4$, $+3.7$), as on HR-8K ($39\times$; $+6.1$, $+5.0$, $+7.2$), while detail at a random region does not
help ($-1.5$ to $+1.6$; slightly negative for Qwen2.5-VL on HR-Bench). Separate significant and non-significant effects
do not by themselves establish a difference, so we test the region$\times$detail interaction directly,
$(X-X_\text{lo})-(\text{Rnd}X-\text{Rnd}X_\text{lo})$, on the same items. With the own box it is positive on every
HR-Bench cell: HR-4K $+7.5$ \ci{5.0}{10.0}, $+2.6$ \ci{0.9}{4.5}, $+4.9$ \ci{2.6}{7.1}, $+3.3$ \ci{0.3}{6.7}; HR-8K
$+7.6$ \ci{5.3}{10.0}, $+4.6$ \ci{2.4}{7.0}, $+7.4$ \ci{4.9}{10.0}. With the gold region on \vstar it is not
detectable: $+2.1$ \ci{$-$1.0}{5.2}, $+4.2$ \ci{0.0}{8.4}, $+0.5$ \ci{$-$2.6}{4.2}, $+1.0$ \ci{$-$2.6}{4.7}. Our pre-stated expectation that detail would peak
on HR-8K held for two of three models. This is a matched-token test, in base models, of the resolution-disparity
account LFPC~\cite{zhao2026learning} proposes for agents. In a preregistered post-freeze extension (E13, Supp.~S4; Qwen2.5-VL, \vstar), we resampled the same overview to
0.25\,MP of information at an unchanged visual-token count and matched each no-detail crop exactly to its partner's
tokens. The estimated detail benefit at the gold region increased by $+6.8$~\ci{2.1}{11.5} points, with no detected
benefit at a random region; however, the registered overview-only manipulation check was not met ($-4.2$, $p=0.066$).

\textbf{When does restored detail pay off? (exploratory).} Regressing the per-item detail value $Y(X)-Y(X_\text{lo})$
(8{,}628 units) on image geometry alone, the ratio $r$ of real region pixels in the crop to those in the full view
tracks mean detail value across held-out model$\times$benchmark cells (correlation 0.79 with models and images held
out; 0.71 with models and benchmarks held out), and within benchmarks ($+2.4$ points per log unit of $r$,
\ci{1.8}{2.9}). The same features do not predict detail value at random regions ($+0.3$, \ci{$-$0.1}{0.6}).
Item-level skill is small (2--3\% MSE reduction), and every benchmark was inspected beforehand; we report a regularity,
not a validated prediction.

\textbf{Target size} (associational; supplement): gold-region gains are largest for targets under 0.1\% of the image ($+18$ to
$+24$) and diminish above 10\%. \textbf{Negative results:} InternVL3's own-box effect is not detectable on \vstar
($+2.1$ n.s.) or TextVQA; the gold--self-box contrast suggests that self-localization remains limiting.

\subsection{Extra views do not help on VizWiz}
\label{sec:natural}
On VizWiz, repeating the image reduces accuracy by 2.7--8.5 points across the four models; even the gold region is net negative in three of
four (G$-$A0: $-1.7$ to $-7.7$; Gemma~4 $+1.3$ n.s.). Target-avoiding crops hurt beyond a second look. Reversing the
image order (crop first) leaves the \vstar region effects intact (gold $+20.4$, self-box $+9.4$; order differences
n.s.) and deepens the VizWiz harm; only the small VizWiz gold-localization effect is order-sensitive
($+4.7\rightarrow+1.7$ n.s.), and we report it as fragile.

\subsection{Published selectors and their random controls}
\label{sec:selectors}
\begin{table}[t]
\centering\scriptsize\setlength{\tabcolsep}{3pt}
\caption{Published selectors on Qwen2.5-VL, each with a random relocation of its own crop. HiDe (native) uses its
official 12.8\,MP setting; HiDe (aligned) uses our 1\,MP view, 0.4\,MP slot, prompt and engine.}
\label{tab:selectors}
\resizebox{\linewidth}{!}{\input{tables/table2_selectors}}
\end{table}
ViCrop's plain recipe yields essentially no advantage over size-matched random crops on HR-Bench ($-0.2$, $+0.1$); its tiled variant shows modest localization with
n.s.\ net gains (\cref{tab:selectors}). HiDe at its native setting reaches 93.2\% on \vstar; randomly relocating its exact composite reduces accuracy by $9.4$~\ci{4.7}{14.1} points, and keeping the background (union crop)
costs $5.8$ \ci{1.6}{10.0}. On our common protocol (same 1\,MP view, 0.4\,MP slot, prompt and engine; two-image arms
token-matched within 2\%), HiDe's localization is $+5.8$~\ci{1.1}{10.5}, its background removal is $+2.6$
\ci{$-$1.0}{6.3}, and HiDe vs.\ the model's own box shows \textbf{no statistically detectable difference},
$-0.5$~\ci{$-$6.8}{5.8}; aligned HiDe and self-box remain 13.6 and 13.1 points below the gold-crop net gain, respectively. HiDe itself reports its attention-based
regions $+9.4$ points above boxes predicted by the base model under its own protocol~\cite{liu2025hide}. The native and
aligned settings differ in resolution, token count, prompt, engine and box source at once, so we do not attribute
either discrepancy to any single factor.
\subsection{Zoom agents: answers vs.\ search control}
\label{sec:agents}
\begin{table*}[t]
\centering\scriptsize\setlength{\tabcolsep}{2.2pt}

\caption{\textbf{Zoom-agent accuracy and stopping under randomized tool returns.} Accuracy uses the agent's requested crops; completion compares requested and randomized returns. $\Delta\mathrm{Acc}$ and $\Delta\mathrm{NCL}$ report changes under randomization, while TS measures next-turn answering (requested minus random).
All differences are in percentage points; 95\% confidence intervals are shown in the table.}

\label{tab:agents}
\resizebox{\textwidth}{!}{\input{tables/table6_agent_diagnostics}}
\end{table*}

\textbf{Same call rate, different vulnerability.} On TextVQA, Mini-o3 and Pixel Reasoner call the tool at nearly identical rates (0.92 vs.\ 0.91) with similar accuracy (83.3 vs.\ 86.8). Under random returns, accuracy changes by $-9.7$
\ci{$-$11.8}{$-$7.6} and $-0.1$ \ci{$-$1.3}{1.1} points, respectively. Search-control sensitivity differs much more
than matched-depth answer sensitivity (TS $+58.4$ vs.\ $+4.0$; AS $-1.0$ vs.\ $-0.2$). By \cref{eq:e3}, the
non-completion component accounts for 7.6 of Mini-o3's 9.7-point accuracy loss (completion 96\%$\to$86\%).
A second contrast appears on \vstar: Pixel Reasoner and DeepEyes both reach 82.7\% accuracy with about one call per item, yet Pixel Reasoner's stopping
responds weakly but consistently to returned content (TS $+3$ to $+5$ on all four benchmarks, stable at 2\,MP) while DeepEyes shows no detectable response on its evaluated benchmarks. These post-hoc contrasts illustrate
differences in behavior, rather than prospective predictions.

\begin{figure*}[t]
\centering
\includegraphics[width=0.9\linewidth]{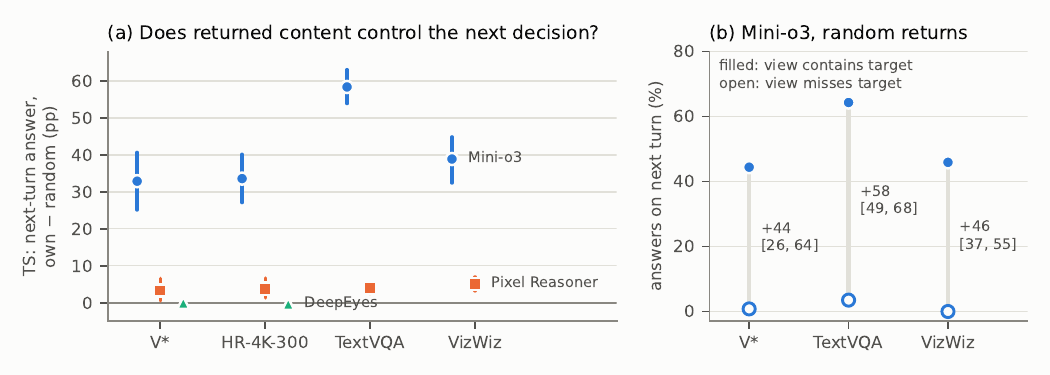}
\caption{\textbf{(a)} Search-control sensitivity TS: how much more often each agent answers right after its first
return when the tool returns the requested region rather than a random one of the same size (95\% CIs).
\textbf{(b)} Mini-o3's random-crop arm: next-turn answer rate after a return that contains vs.\ misses the target,
with the propensity-stratified difference.}
\label{fig:hazard}
\end{figure*}

\textbf{Same accuracy, different responses to evidence (\cref{tab:agents}).} With their own crops, the three agents
reach 87.4\%, 82.7\%, and 82.7\% on \vstar, approximately 1--5 points above their respective tool-free accuracies (82.2, 81.7, 81.2), consistent with
modest tool-availability effects noted by MED~\cite{ma2026does}. On \vstar their forced answers change little with what the tool returns (AS $-2.6$ n.s., 0.0,
$-0.5$ n.s.), consistent with~\cite{zhao2026learning,peng2026should,wang2026illusion}. This is not universal: elsewhere
$|\mathrm{AS}|\le3.1$, but on HR-8K Mini-o3's AS is $-7.4$~\ci{$-$10.0}{$-$4.9}. Their search control differs
sharply: TS is $+32.9$~\ci{25.1}{40.7} for Mini-o3 on \vstar and $+22$ to $+58$ on every benchmark, versus $+3$ to $+5$ for Pixel Reasoner across four benchmarks and near zero for DeepEyes on two. In the gold-based variant, target-containing rather than target-missing random returns are associated with higher
Mini-o3 next-turn answer rates (\cref{fig:hazard}) by $+44$~\ci{26}{64} (\vstar), $+59$ (TextVQA), and $+46$ (VizWiz) points after propensity stratification; this
replicates under sampling. On \vstar, random-return accuracies are 52.9\%, 82.7\%, and 82.2\% for Mini-o3, Pixel Reasoner, and DeepEyes.
By \cref{eq:e3}, the change in NCL accounts for 77--88\% of Mini-o3's official-accuracy loss on \vstar,
HR-Bench, and TextVQA. On natural photos Mini-o3's
TS is largest ($+39$ VizWiz, $+58$ TextVQA) although tool availability lowers its accuracy there (TAE $-4.5$, $-2.6$):
evidence-gated stopping and useful evidence are different properties.

\textbf{Robustness of Mini-o3 non-completion.} The effect persists under sampling (a 21--24-point gap),
truthful tool labels, a 32-round limit (no whole-image run recovers, whereas 23--30\% of random-crop runs do),
and checks for repeated requests. On items it answers correctly at matched depth under both evidence types, irrelevant
returns still raise the round-limit rate by $+36$ to $+69$ points on \vstar and HR-Bench and $+15$ to $+32$ on TextVQA
and VizWiz.

\textbf{Comparison with CauAudit.} CauAudit~\cite{wang2026illusion} reports Mini-o3 at 23.6\% on \vstar under
corruption, 84.8\% at the call limit and 36.6\% after forcing; we obtain 52.9\%, 40.3\% and 83.8\%. Clean accuracy
agrees (87.8 vs.\ 87.4). From its paper and released code we document four protocol differences, none of which we
tested experimentally: its released corruption routine seeks non-overlapping crops with a minimum-overlap fallback (ours samples uniformly and permits overlap); its
forced answer is an instruction followed by sampled generation (ours pre-fills the answer tag under greedy decoding);
it samples at temperature 1.0; and it does not stop generation at the tool tag. Descriptively, among our runs in which
no return happened to contain the target, official accuracy is 25.0\% with 69.7\% at the limit, close to its figures;
this subset is selected by the trajectory, not randomized, so it is consistent with, not a reproduction of, its
result. Forced accuracy in that subset (80.3\%) still differs from 36.6\%, so reported forced-answer accuracies should
state how the answer was elicited.

\textbf{First-view resolution (registered extensions).} The agents see the full image at different resolutions
($\le$2\,MP Mini-o3, $\le$4\,MP Pixel Reasoner, $\le$12.8\,MP DeepEyes), so one-look behaviour might simply reflect a
sharp first view. We re-ran Pixel Reasoner and DeepEyes with the first view capped at 2\,MP, everything else fixed
(crops still cut from the original; first-turn prompts shrink from 4.7--16.8k to 2.9--3.0k tokens). One-look
behavior persists: mean calls change by at most 0.01 and the share of runs with two or more calls by at most
0.7 points; we detect no changes in answer accuracy or next-step answer sensitivity (all eight registered
resolution and interaction tests, Holm $p=1.0$). The lower resolution costs accuracy (Pixel Reasoner on \vstar: $-5.8$ \ci{$-$10.5}{$-$1.0}
without the tool, $-5.8$ with it), and mean call counts show no meaningful increase; where the tool partly offsets the
loss (DeepEyes, HR-4K-300 at 2\,MP: $+3.7$ \ci{$-$0.3}{7.7}), random crops yield the same observed accuracy as the agent's own.
Conversely, we degraded Mini-o3's first view from 2 to 1\,MP (registered, with a same-session 2\,MP reference and a
prompt-matched control that answers under the tool prompt before any call). Two registered hypotheses passed: its
stopping stays content-gated (TS $+34.4$ \ci{27.0}{42.3} on \vstar and $+35.0$ \ci{28.3}{41.7} on HR-4K-300, vs.\
$+26.2$ and $+33.5$ at 2\,MP), and random returns still cost mostly through non-completion ($\Delta$NCL $+22.5$,
$+20.0$). Two failed: mean calls show no detectable increase (2.20$\to$2.21 on \vstar, 1.88$\to$1.95 on HR), and no
additional tool recovery is detected (difference in tool effect $+1.6$ \ci{$-$5.2}{8.4} and $-2.0$ \ci{$-$7.7}{3.7}; the
intervals do not exclude a modest recovery). Content-gated stopping did not yield a detectable increase in search or
additional tool recovery under the tested degraded first views, and we do not treat TS as predicting either. The absence of a detected call-count change is consistent
with Mini-o3's own pixel-budget ablation, which reports 6.3 vs.\ 6.5 average turns at 1 vs.\ 2\,MP (but 8.0 at
0.5\,MP and 1.0 at 12\,MP)~\cite{lai2026mini}, so our statement is limited to the budgets we tested. Within those
budgets, a degraded overview cost about as much accuracy with the zoom tool as without it in all three agents
(\cref{tab:degrade}), although the tool returns full-resolution crops.

%% file: tables/table1_ladder.tex
\begin{tabular}{llrrrrr}
\toprule
Effect & Model & V* & HR-4K & HR-8K & TextVQA & VizWiz \\
\midrule
Second look & Qwen2.5-VL & +1.0 & +1.4 & +0.8 & -1.4 & \textbf{-3.9} \\
 & InternVL3 & -1.6 & +1.4 & +0.6 & \textbf{-2.2} & \textbf{-2.7} \\
 & Qwen3-VL & \textbf{-5.8} & \textbf{-2.9} & \textbf{-4.2} & \textbf{-6.3} & \textbf{-8.5} \\
 & Gemma 4$^\S$ & +0.0 & +1.7 & +3.0 & -1.5 & \textbf{-5.7} \\
\midrule
Resolution & Qwen2.5-VL & -3.1 & -- & -- & \textbf{-1.6} & \textbf{-3.6} \\
 & InternVL3 & -1.6 & -- & -- & -1.0 & -0.2 \\
 & Qwen3-VL & +2.1 & -- & -- & -0.9 & -0.5 \\
 & Gemma 4$^\S$ & -0.5 & -- & -- & +1.7 & \textbf{+3.7} \\
\midrule
Gold loc. & Qwen2.5-VL & \textbf{+24.1} & -- & -- & \textbf{+5.2} & \textbf{+5.3} \\
 & InternVL3 & \textbf{+29.3} & -- & -- & \textbf{+5.0} & +1.2 \\
 & Qwen3-VL & \textbf{+27.2} & -- & -- & \textbf{+6.3} & +1.2 \\
 & Gemma 4$^\S$ & \textbf{+43.5} & -- & -- & \textbf{+6.6} & \textbf{+3.3} \\
\midrule
Self-box loc. & Qwen2.5-VL & \textbf{+8.4} & \textbf{+11.4} & \textbf{+17.0} & \textbf{+2.6} & \textbf{+3.2} \\
 & InternVL3 & +2.1 & \textbf{+6.6} & \textbf{+7.1} & -0.1 & +0.5 \\
 & Qwen3-VL & \textbf{+11.5} & \textbf{+12.4} & \textbf{+15.0} & \textbf{+3.6} & \textbf{+1.7} \\
 & Gemma 4$^\S$ & \textbf{+7.9} & \textbf{+11.7} & \textbf{+7.3} & \textbf{+4.3} & +1.7 \\
\midrule
Gold net & Qwen2.5-VL & \textbf{+22.0} & -- & -- & \textbf{+2.2} & \textbf{-2.2} \\
 & InternVL3 & \textbf{+26.2} & -- & -- & +1.8 & -1.7 \\
 & Qwen3-VL & \textbf{+23.6} & -- & -- & -0.9 & \textbf{-7.7} \\
 & Gemma 4$^\S$ & \textbf{+42.9} & -- & -- & \textbf{+6.8} & +1.3 \\
\bottomrule
\end{tabular}

%% file: tables/table5_region_vs_detail.tex
\begin{tabular}{llcccc}
\toprule
Benchmark (downscale) & Effect & Qwen2.5-VL & InternVL3 & Qwen3-VL & Gemma 4$^\S$ \\
\midrule
V* (3.4$\times$), gold & region, no added detail & \textbf{+22.0} & \textbf{+25.1} & \textbf{+26.7} & \textbf{+42.4} \\
 & added detail at target & +2.1 & +3.1 & +1.1 & +0.0 \\
 & added detail at random region & +0.0 & -1.1 & +0.5 & -1.1 \\
\midrule
V* (3.4$\times$), self-box & region, no added detail & \textbf{+7.8} & +2.6 & \textbf{+14.7} & \textbf{+9.9} \\
 & added detail at target & +0.5 & -1.1 & -2.1 & -0.5 \\
 & added detail at random region & +0.0 & -0.5 & +1.1 & +1.6 \\
\midrule
TextVQA (1.0$\times$), gold & region, no added detail & \textbf{+5.4} & -- & -- & -- \\
 & added detail at target & +0.1 & -- & -- & -- \\
 & added detail at random region & +0.3 & -- & -- & -- \\
\midrule
HR-4K (17$\times$), self-box & region, no added detail & \textbf{+3.9} & \textbf{+4.0} & \textbf{+7.5} & \textbf{+8.3} \\
 & added detail at target & \textbf{+6.2} & \textbf{+2.9} & \textbf{+5.4} & \textbf{+3.7} \\
 & added detail at random region & \textbf{-1.2} & +0.2 & +0.5 & +0.3 \\
\midrule
HR-8K (39$\times$), self-box & region, no added detail & \textbf{+9.4} & \textbf{+2.5} & \textbf{+7.6} & -- \\
 & added detail at target & \textbf{+6.1} & \textbf{+5.0} & \textbf{+7.2} & -- \\
 & added detail at random region & \textbf{-1.5} & +0.4 & -0.1 & -- \\
\bottomrule
\end{tabular}

%% file: tables/table2_selectors.tex
\begin{tabular}{lcccccc}
\toprule
 & \multicolumn{3}{c}{Region effect (X $-$ Rnd X)} & \multicolumn{3}{c}{Net (X $-$ A0)} \\
Selector & V* & HR-4K & HR-8K & V* & HR-4K & HR-8K \\
\midrule
ViCrop & +5.2 & -0.2 & +0.1 & +3.1 & -1.1 & \textbf{-2.1} \\
ViCrop (tiled) & \textbf{+8.9} & \textbf{+2.5} & \textbf{+4.9} & +5.8 & +2.0 & +1.5 \\
Self-box (ours) & \textbf{+8.4} & \textbf{+11.4} & \textbf{+17.0} & \textbf{+8.9} & \textbf{+11.0} & \textbf{+15.2} \\
HiDe$^\dagger$ & \textbf{+9.4} & \textbf{+7.0} & -- & \textbf{+9.9} & \textbf{+5.3} & -- \\
HiDe, aligned$^\ddagger$ & \textbf{+5.8} & -- & -- & \textbf{+8.4} & -- & -- \\
\bottomrule
\end{tabular}

%% file: tables/table6_agent_diagnostics.tex
\begin{tabular}{llrrlllllll}
\toprule
Agent & Bench & $n$ & Acc & TAE & Compl.\ own/rnd & $\Delta$Acc (rnd$-$own) & $\Delta$NCL (rnd$-$own) & AS (matched depth) & TS (next-turn answer) & Calls own/rnd \\
\midrule

Mini-o3 & V* & 191 & 87.4 & $+5.2$ {\scriptsize[-0.5, +11.0]} & 95 / 59 & $-34.6$ {\scriptsize[-42.4, -26.7]} & $+28.8$ {\scriptsize[+22.0, +35.6]} & $-2.6$ {\scriptsize[-6.3, +1.1]} & $+32.9$ {\scriptsize[+25.1, +40.7]} & 2.0 / 6.4 \\
Mini-o3 & HR-4K & 800 & 74.2 & $+7.4$ {\scriptsize[+4.1, +10.6]} & 90 / 60 & $-24.9$ {\scriptsize[-28.2, -21.5]} & $+21.8$ {\scriptsize[+18.6, +24.9]} & $-2.9$ {\scriptsize[-5.0, -0.8]} & $+33.4$ {\scriptsize[+29.6, +37.3]} & 2.2 / 6.1 \\
Mini-o3 & HR-4K-300 & 300 & 79.3 & $+10.0$ {\scriptsize[+4.7, +15.3]} & 93 / 61 & $-26.0$ {\scriptsize[-31.7, -20.3]} & $+22.7$ {\scriptsize[+17.7, +27.7]} & -- & $+33.6$ {\scriptsize[+27.1, +40.2]} & 2.0 / 5.9 \\
Mini-o3 & HR-8K & 800 & 67.8 & $+6.4$ {\scriptsize[+2.9, +9.9]} & 87 / 52 & $-27.8$ {\scriptsize[-31.2, -24.2]} & $+21.4$ {\scriptsize[+18.1, +24.6]} & $-7.4$ {\scriptsize[-10.0, -4.9]} & $+22.1$ {\scriptsize[+18.8, +25.5]} & 2.6 / 6.7 \\
Mini-o3 & TextVQA & 1000 & 83.3 & $-2.6$ {\scriptsize[-4.4, -0.9]} & 96 / 86 & $-9.7$ {\scriptsize[-11.8, -7.6]} & $+7.6$ {\scriptsize[+5.8, +9.4]} & $-1.0$ {\scriptsize[-2.4, +0.4]} & $+58.4$ {\scriptsize[+53.9, +63.1]} & 0.9 / 2.7 \\
Mini-o3 & VizWiz & 816 & 58.2 & $-4.5$ {\scriptsize[-6.9, -2.2]} & 91 / 87 & $-2.6$ {\scriptsize[-4.4, -0.7]} & $+3.1$ {\scriptsize[+1.6, +4.5]} & $+0.6$ {\scriptsize[-0.9, +2.1]} & $+38.9$ {\scriptsize[+32.4, +44.9]} & 1.2 / 2.1 \\
Pixel Reasoner & V* & 191 & 82.7 & $+1.0$ {\scriptsize[-2.6, +4.7]} & 100 / 100 & $+0.0$ {\scriptsize[+0.0, +0.0]} & $+0.0$ {\scriptsize[+0.0, +0.0]} & $+0.0$ {\scriptsize[+0.0, +0.0]} & $+3.3$ {\scriptsize[+0.5, +6.6]} & 1.0 / 1.0 \\
Pixel Reasoner & HR-4K-300 & 300 & 72.0 & $-1.3$ {\scriptsize[-6.0, +3.3]} & 100 / 100 & $-2.7$ {\scriptsize[-5.0, -0.7]} & $+0.0$ {\scriptsize[+0.0, +0.0]} & $-3.1$ {\scriptsize[-5.5, -1.0]} & $+3.8$ {\scriptsize[+1.3, +6.7]} & 0.8 / 0.8 \\
Pixel Reasoner & TextVQA & 1000 & 86.8 & $+1.9$ {\scriptsize[-0.1, +3.8]} & 100 / 100 & $-0.1$ {\scriptsize[-1.3, +1.1]} & $-0.1$ {\scriptsize[-0.3, +0.0]} & $-0.2$ {\scriptsize[-1.5, +1.0]} & $+4.0$ {\scriptsize[+2.5, +5.4]} & 0.9 / 1.0 \\
Pixel Reasoner & VizWiz & 816 & 70.7 & $+3.3$ {\scriptsize[+1.1, +5.6]} & 100 / 100 & $-0.6$ {\scriptsize[-1.8, +0.6]} & $+0.0$ {\scriptsize[+0.0, +0.0]} & $-0.3$ {\scriptsize[-1.5, +0.9]} & $+5.1$ {\scriptsize[+3.2, +7.0]} & 0.7 / 0.8 \\
DeepEyes & V* & 191 & 82.7 & -- & 100 / 100 & $-0.5$ {\scriptsize[-2.6, +1.0]} & $+0.0$ {\scriptsize[+0.0, +0.0]} & $-0.5$ {\scriptsize[-2.6, +1.0]} & $+0.0$ {\scriptsize[+0.0, +0.0]} & 1.0 / 1.0 \\
DeepEyes & HR-4K-300 & 300 & 71.7 & -- & 99 / 99 & $+1.3$ {\scriptsize[+0.3, +2.7]} & $+0.0$ {\scriptsize[+0.0, +0.0]} & $+1.3$ {\scriptsize[+0.3, +2.7]} & $-0.3$ {\scriptsize[-1.0, +0.0]} & 1.0 / 1.0 \\
\bottomrule
\end{tabular}

%% file: sec/6_discussion.tex
\begin{table}[t]
\centering\scriptsize\setlength{\tabcolsep}{2.5pt}
\caption{Degrading the first view (registered extensions). $\Delta$: lower-budget minus higher-budget
accuracy. Within these budgets we detect neither increased search nor additional recovery attributable to the tool.
$^{\dagger}$Random crops yield the same observed accuracy (70.3\%).}
\label{tab:degrade}
\resizebox{\linewidth}{!}{\begin{tabular}{llcccc}
\toprule
Agent (first view) & Bench & $\Delta$ no tool & $\Delta$ own crop & Calls & TS \\
\midrule
Pixel R.\ (4$\to$2\,MP) & \vstar & $-5.8$ & $-5.8$ & 0.95$\to$0.94 & $+5.0\to+4.4$ \\
 & HR-4K-300 & $-1.3$ & $-0.3$ & 0.80$\to$0.78 & $+3.4\to+3.9$ \\
DeepEyes ($\le$12.8$\to$2\,MP) & \vstar & $-3.1$ & $-2.6$ & 1.00$\to$1.00 & $0.0\to0.0$ \\
 & HR-4K-300 & $-5.0$ & $-2.0^{\dagger}$ & 1.02$\to$1.01 & $0.0\to-0.3$ \\
Mini-o3 (2$\to$1\,MP) & \vstar & $-8.4$ & $-6.8$ & 2.20$\to$2.21 & $+26.2\to+34.4$ \\
 & HR-4K-300 & $-6.3$ & $-8.3$ & 1.88$\to$1.95 & $+33.5\to+35.0$ \\
\bottomrule
\end{tabular}}

\end{table}

\section{Discussion and Limitations}
\label{sec:discussion}

\textbf{Evaluation recommendations.}
Final accuracy alone cannot explain why test-time
zoom helps or fails. We recommend four controls:
(1) size-matched random relocation of selected crops;
(2) token-matched selected and random regions without
added detail, with the full-view downscale ratio reported;
(3) model-predicted boxes and repeated full views as
baselines; and (4) for zoom agents, separate reporting
of official accuracy, forced-answer accuracy, completion,
answer sensitivity (AS), and stopping sensitivity (TS).
The forcing procedure and first-view resolution should
also be specified.

\textbf{Computational cost.}
These evaluations require additional inference.
On \vstar, a Qwen2.5-VL selector's answer costs
approximately 1.8k tokens, while the complete
base-model protocol costs about 6.4$\times$ as many
answering tokens, excluding region-selection cost.
For agents, randomized returns require roughly
1.0$\times$ the original generations for one-look
agents and 1.4--2.6$\times$ for Mini-o3, reaching
5.4$\times$ wall-clock time on HR-4K-300.
Testing further image-resolution budgets would
increase these costs.

\textbf{Relation to prior evaluations.}
The proposed controls are not routinely included
together in existing zoom evaluations.
HiDe~\cite{liu2025hide} compares against
model-predicted boxes under its native protocol,
while Mini-o3~\cite{lai2026mini} examines
different pixel budgets. Randomized tool returns
and forced-answer evaluations also appear in
recent audits~\cite{zhao2026learning,
peng2026should,wang2026illusion}.
Our contribution is to combine these measurements
with matched-region controls and explicit
completion-aware accounting.
Implementation details appear in the supplement.

\textbf{Scope and limitations.}
Our four base MLLMs cover dynamic resolution
(Qwen2.5-VL and Qwen3-VL), dynamic tiling
(InternVL3), and fixed visual-token budgets
(Gemma~4), under approximately 1\,MP full views
and 0.4\,MP crop slots. The relative contributions
of localization and detail may change at other
resolutions or with multi-crop and mosaic methods,
which we did not systematically evaluate.

The three zoom agents share a Qwen2.5-VL-based
7B backbone but differ in prompts, tool interfaces,
coordinate systems, and inference limits.
Their behavioral differences therefore cannot be
attributed to specific training choices.
TAE, AS, and TS measure distinct, non-additive
contrasts; only \cref{eq:e3} provides an exact
accounting identity. Forced-answer accuracy also
depends on the elicitation procedure, affecting
$\mathrm{Acc}^f$, NCL, and AS, but not completion
or TS.

Gold-region controls are limited to \vstar,
TextVQA, and VizWiz. Published-selector
comparisons use one base model, while Gemma~4
uses smaller 300-item subsets and a different
visual-token regime. Target-size analyses are
associational, and detail-value regularity
is exploratory. Random-crop confidence intervals
reflect one seeded placement per item or call,
rather than variation across independent
placement seeds. Post-freeze extensions were
registered before their outcomes, whereas
exploratory analyses were not. The
conclusions about first-view resolution apply only to
the tested budgets.

\section{Conclusion}
\label{conclusion}
Test-time zoom does more than increase image
resolution. Its value depends on where a model
looks, what additional detail it receives, and
how that evidence shapes subsequent decisions.
Across four MLLMs, selecting the relevant region
accounts for most gold-crop gains on \vstar,
even without additional detail, while higher
resolution becomes more useful when the full
image is heavily downscaled. Repeated views
offer no consistent benefit, and published
region selectors do not always outperform
the model's own predicted boxes. For zoom agents, returned visual evidence also
shapes whether the model answers or continues
searching, even when forced-answer accuracy
changes little. Consequently, lower official
accuracy may reflect unfinished searches rather
than incorrect answers. Together, these findings
show that final accuracy and tool-call frequency
cannot fully explain the benefits or failures
of test-time zoom.

%% file: sec/7_llm_statement.tex
\section*{LLM Usage Statement}

OpenAI's ChatGPT was used in an assistive capacity to
improve the clarity, grammar, structure, and presentation
of author-written manuscript text. All experimental
implementations, evaluations, statistical analyses, and
reported findings were reviewed and verified by the
authors. The authors retained full responsibility for
the research methodology, scientific interpretation,
conclusions, and accuracy of the manuscript.
No LLM-generated synthetic data or annotations were used.

%% file: sec/S_supplement_reviewed.tex
\noindent Unless attributed to prior work, numbers below are derived from logged per-call outputs using
the accompanying code package (\cref{sec:repro}). Paired effects are reported in percentage points with 95\%
image-clustered bootstrap CIs (10{,}000 resamples, seed 20261022) unless stated otherwise.

\section{Protocols}
\label{sec:protocols}
\paragraph{Base-model ladder.} Image~1 is the full photo resized to at most 1{,}003{,}520 pixels (sides multiples of
the model's patch size). Every two-image arm adds one second image resized to 401{,}408 pixels and uses one prompt:
``The first image is the full photo. The second image is an additional view taken from the same photo.'' followed by
the question (multiple-choice options shuffled per item with a fixed seed; short-answer questions ask for a short
answer). InternVL3 letterboxes the second image to $896^2$ so that every arm uses the same tile count; Gemma~4 rescales
every image to a 560-soft-token budget ($\approx$530 tokens per image), with thinking disabled. Decoding is greedy with
256 answer tokens (Qwen3-VL: 1{,}024). G is the union of gold boxes padded 20\% per side with a minimum side of 15\% of
the short side; RndG has G's size at a seeded uniform location; CG has G's size and zero target overlap; SB is the
model's own box (see Self-box below). $X_\text{lo}$ is the same region as $X$ cut from the
1\,MP full view and resized into the same slot, so it carries no pixels beyond image~1. Two-image arms are matched at the
budget level: every second image gets the same nominal slot (401{,}408 pixels), and arm medians agree closely (median
input tokens on \vstar for Qwen2.5-VL: 1{,}834--1{,}837). Because each image is rounded to the model's patch grid,
per-item prompt lengths still differ slightly. A read-only audit of the logs found per-item spreads across the
ladder's two-image arms of up to 6.1\% (Qwen3-VL, VizWiz; 95th percentile $\le$2.6\% in every cell), and gaps between
an arm and its no-added-detail counterpart of up to 5.9\% (none for InternVL3, whose second images are letterboxed).
In a post hoc sensitivity analysis that keeps only items whose four region-vs-detail arms are exactly token-matched,
every conclusion of the region-versus-detail experiment (E9) is unchanged: the gold recovery shares on \vstar are 93, 86, 98 and 101\%, every HR-Bench
self-box interaction stays positive with a CI excluding 0 (e.g.\ Qwen2.5-VL HR-4K $+7.65$ \ci{5.10}{10.34}), and the
\vstar gold interactions stay non-significant. The frozen E9 results are unchanged.

\paragraph{Self-box.} The locate call sees the same full view as image~1 (greedy, at most 128 tokens).
Qwen2.5-VL, Qwen3-VL and Gemma~4 receive \texttt{Question: \{question\}\textbackslash n Which region of the image
contains the information needed to answer this question? Do not answer the question. Output only the bounding box as
JSON: \{"bbox\_2d": [x1, y1, x2, y2]\}}. InternVL3 receives its grounding format, \texttt{Please provide the
bounding box coordinate of the region this sentence describes: <ref>the part of the image needed to answer the
question "\{question\}"</ref>}. The first bracketed group of four numbers in the output is read as the box: in
pixels of the view the model saw (Qwen2.5-VL); as $[x_0,y_0,x_1,y_1]$ on a 0--1000 grid (InternVL3, Qwen3-VL); or as
$[y_0,x_0,y_1,x_1]$ on a 0--1000 grid (Gemma~4's native format, checked on a smoke set before the run). It is mapped
to source pixels and clipped to the image. A missing group or a side under 2 pixels is a failure; the item then
uses the whole image (SB equals R), so no item leaves the denominator (Qwen2.5-VL 0.5\%, InternVL3 0.0\%, Qwen3-VL
2.4\%, Gemma~4 9.8\%). The box gets G's padding (20\% per side, minimum side 15\% of the short side, shifted but
never shrunk to fit the image); published selectors' boxes are used as their code outputs them, only clipped. Each
random control (RndG, RndSB, RndX) keeps its own crop's size and aspect ratio at a uniform location from a generator
seeded by the item and arm; CG redraws (up to 2{,}000 times) until it has zero overlap with the gold union. We did
not ablate the locate prompt or its decoding.

\paragraph{Scoring.} Multiple choice: the parsed option letter, or an exact match of the option text (trailing
punctuation ignored); short answers: VQA soft accuracy against the reference answers. A scorer fix for option text with
a trailing period changed 14 decisions in total ($\le$0.7 points in any cell), none in the main ladder.

\paragraph{Agents.} Each runner reproduces the agent's released evaluation loop: Mini-o3 (relative-coordinate
\texttt{<grounding>} calls, crops from the raw image through the official \texttt{process\_image}, first view and
crops capped at 2\,MP, at most 12 rounds, greedy, stop at \texttt{</grounding>}); Pixel Reasoner (qwen-agent tool
schema, normalized coordinates with 0.1 padding, first view $\le$4\,MP, a run is cut at a fifth call request, 12{,}088
tokens or 16 images, answers in \texttt{\textbackslash boxed\{\}}); DeepEyes (\texttt{image\_zoom\_in\_tool} with
absolute coordinates, first view at native resolution up to 12.8\,MP, stop strings of its HR-Bench evaluation script,
at most 11 generations). Only the tool's return changes between arms: the requested crop; a crop of the same size at a
seeded uniform location in the same source image; the whole source image at the requested crop's pixel count; and, for
Mini-o3, the gold crop at the requested pixel count on the first call (G1). Runs without an answer get one more turn
with the answer tag pre-filled (64 greedy tokens), which defines the forced score. Matched-depth forcing (F1) replaces
every natural answer by a forced one right after the number of returns the own-crop run reached.

\paragraph{Random returns.} A random return has the requested crop's size and lies in the image the request refers
to (the original or, for Mini-o3 and Pixel Reasoner, an earlier returned view). Its location is pseudorandom: it is
generated from a hash of the item ID, arm and call index and sampled uniformly among the positions where a crop of
the requested geometry fits. The draw does not use image content, but the trajectory is adaptive: whether a later
call occurs, which view it refers to and what crop it requests can depend on earlier returns. TS uses only the
first return, whose request precedes any return. Mini-o3's sampled-decoding runs use the same placement generator,
so they vary placements only through the requested crops and are not independent placement replicates. The 400
placements behind the propensity strata are simulated geometrically (the share of uniform placements of the
requested crop in its source view that contain $\ge$50\% of the gold union); no model is run on them.

\paragraph{DeepEyes reproduction.} With our per-item shuffled options DeepEyes scores 82.7\% on \vstar; with the
released evaluation's option order (correct option always first) it scores 88.5\% (191 items); on a 64-item subset
it scores 89.1\% with the released \vstar stop strings and 90.6\% with the HR-Bench ones, close to the published
90.1\%. All reported multiple-choice results
use shuffled options.

\section{Registrations and timeline}
The analysis plan, all amendments and every extension are in the registration log of the code package, each dated
before its outcomes were seen: main ladder and agent runs (original plan); Mini-o3 follow-ups F1--F3 (matched depth,
sampling seeds, 32 rounds, truthful labels); HiDe native and aligned; Pixel Reasoner and DeepEyes; E8 image order; E9
region vs.\ detail and its extension to four models; Gemma~4 (E10); and the post-freeze extensions E11 (agent first
view, native vs.\ 2\,MP), E12 (Mini-o3, 2 vs.\ 1\,MP) and E13 (overview degradation within images, Sec.~S4;
amended once before any inference). The agent diagnostics table, the CauAudit comparison, the
detail-value regularity and the TextVQA illustration were computed after the results were frozen and are not
registered; the paper labels them as exploratory or illustrative.

\section{Additional base-model results}
\begin{table}[ht]
\centering\scriptsize\setlength{\tabcolsep}{3pt}
\caption{E8 image order (Qwen2.5-VL): identical images and tokens, crop shown first, prompt references swapped. Four of
five effects meet the pre-stated stability criterion; the VizWiz gold-region effect does not (with the crop first,
answers to informative views say ``unanswerable'' more often: 7.0\%$\to$11.3\%).}
\begin{tabular}{llccc}
\toprule
Bench & Effect & Original & Crop first & Difference \\
\midrule
\vstar & gold region & $+24.1$ & $+20.4$ & $-3.7$ \ci{$-$9.4}{1.6} \\
\vstar & self-box region & $+8.4$ & $+9.4$ & $+1.1$ \ci{$-$3.7}{5.8} \\
VizWiz-300 & second look & $-4.7$ & $-7.3$ & $-2.7$ \ci{$-$5.3}{0.0} \\
VizWiz-300 & gold net & $-4.0$ & $-7.0$ & $-3.0$ \ci{$-$6.0}{$-$0.3} \\
VizWiz-300 & gold region & $+4.7$ & $+1.7$ & $-3.0$ \ci{$-$7.0}{1.0} \\
\bottomrule
\end{tabular}

\end{table}

\begin{figure}[ht]
\centering
\includegraphics[width=\linewidth]{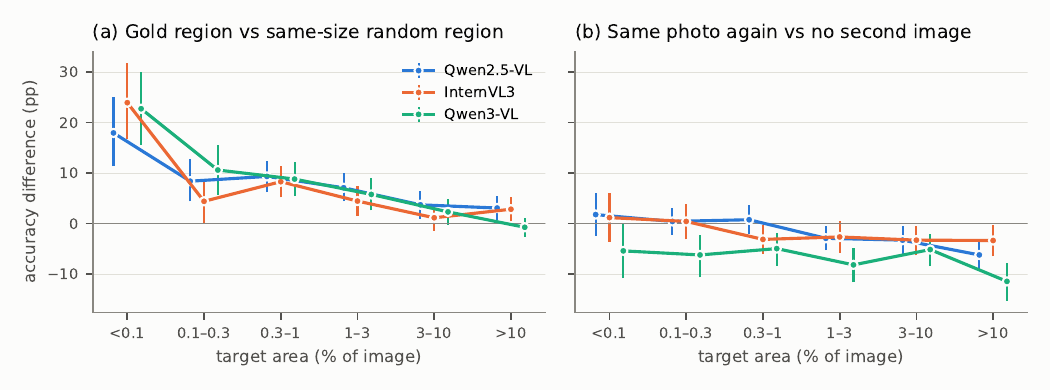}
\caption{Gold-region effect and second-look effect by target size (share of the image), three models; associational.}
\end{figure}

\paragraph{Gemma~4.} With a fixed $\approx$530-token budget per image, Gemma~4's \vstar baseline is low (52.9\%) and
the gold-region effect large ($+43.5$). It reproduces the ladder pattern on all five benchmarks: self-box region
$+7.9$ (\vstar), $+11.7$ (HR-4K-300), $+7.3$ (HR-8K-300), $+4.3$ (TextVQA); second look $0.0$, n.s., n.s., $-1.5$ n.s.
and $-5.7$ \ci{$-$9.3}{$-$2.0} on VizWiz-300. Unlike the other models it gains net from the gold crop on TextVQA
($+6.8$ \ci{4.5}{9.1}) and its VizWiz RndG$-$R is $+3.7$; we did not test why.

\paragraph{Negative results.} A second look never reliably helps and costs accuracy on VizWiz in every model; Qwen3-VL's
\vstar second-look cost ($-5.8$) shrinks to $-1.9$ n.s.\ without 29 items whose two-image answers were truncated.
InternVL3's own box does not localize on \vstar ($+2.1$ n.s.) or TextVQA ($-0.1$). The detail effect was predicted to
peak on HR-8K; it did for two of three models.

\paragraph{Exploratory detail-value regularity.} Units: 8{,}628 (model, item, region source) pairs. Predictors use image
geometry only. Out-of-sample skill (MSE reduction relative to the training mean) for the ratio of real region pixels
is $+2.0\%$ \ci{1.4}{2.6} with models and image groups held out and $+2.5\%$ \ci{1.8}{3.2} with models and benchmarks
held out; downscale alone gives $+0.7\%$ and $+1.2\%$; region size alone $+0.6\%$ and $+0.2\%$ (n.s.). For detail at a
random region, every predictor has skill $\le 0$. All benchmarks were analysed before this analysis.

\section{E13: degrading the overview within images (registered post-freeze extension)}
\label{sec:e13}
\paragraph{Question and registration.} E9's boundary for added detail rests on a comparison across benchmarks, and on
\vstar the no-added-detail arm is near ceiling (G$_\text{lo}$ 93.2\% for Qwen2.5-VL). E13 asks, within the same images,
whether degrading the overview raises the value of restored native detail at the target. It was registered and sealed
before any inference (v1), then amended and resealed before any inference (v2: primary estimand set to $\Delta_D$; exact
within-pair token matching added after a CPU check found one-patch size differences in 30 of 382 E9 pairs). It was run
once, with no other levels, models or prompts.

\paragraph{Design.} Qwen2.5-VL-7B on \vstar (191 items), greedy, the ladder prompt and 0.4\,MP slot. Image~1 has two
levels. L1 is the ladder's full view ($\le$1{,}003{,}520 pixels; median area downscale $3.5\times$). L$\frac14$ reduces
the image to $\approx$250{,}000 pixels (bicubic, antialiased) and resamples it (bicubic) to L1's exact frame (median
information downscale $13.5\times$; HR-4K: $17\times$), so image~1 has the same visual-token grid at both levels
(1{,}207--1{,}276 tokens). Arms per level: A0, G, G$_\text{lo}$, RndG, RndG$_\text{lo}$, with E9's gold and seeded
random coordinates. G and RndG send the identical native crop at both levels. Each no-detail crop is cut from the same
region of that level's image~1 and rendered (bicubic) at the exact size of its full-detail partner, so every pair has an
identical token grid. CPU checks on all 191 items at both levels all passed: same source region within each pair;
identical coordinates, image-1 grids and per-arm image sizes across levels; identical grids within pairs; all images
within budget; only the intended inputs differ. E13's L1 equals E9's inputs except 30 re-rendered no-detail crops on 18
items.

\paragraph{Estimands and rules (registered).} Paired by item; one joint image-clustered bootstrap (10{,}000 resamples,
seed 20261022). Primary: $\Delta_D=[\text{G}-\text{G}_\text{lo}](\text{L}\tfrac14)-[\text{G}-\text{G}_\text{lo}](\text{L1})>0$
with the CI lower bound $>0$; planning power was limited ($\approx$0.30 at $+4.1$), and a CI including 0 would have been
inconclusive. Secondary, Holm over three: S1, the interaction $I=(\text{G}-\text{G}_\text{lo})-(\text{RndG}-\text{RndG}_\text{lo})$
at L$\frac14$; S2, $I(\text{L}\tfrac14)-I(\text{L1})$; S3, the fall in recovery share. Manipulation check (reported, not a
gate): A0(L$\frac14$)$-$A0(L1), with the CI upper bound $<0$. Negative control: detail at a random region at L$\frac14$,
flagged if its CI excludes 0 and its magnitude exceeds 2 points. Outcome rules fixed in advance: a supported primary is
read as a within-image effect for one model on a resampled overview; an unsupported primary would have softened the
boundary to a cross-benchmark association.

\begin{table*}[t]
\centering\footnotesize\setlength{\tabcolsep}{6pt}
\caption{E13 (Qwen2.5-VL, \vstar, $n=191$): every registered test, with image-clustered paired bootstrap CIs.}
{\begin{tabular}{lcc}
\toprule
Accuracy (\%) & L1 & L$\frac14$ \\
\midrule
A0 (overview only) & 73.30 & 69.11 \\
G (gold region, native detail) & 95.81 & 95.81 \\
G$_\text{lo}$ (gold region, no added detail) & 93.72 & 86.91 \\
RndG (random region, native detail) & 71.20 & 68.59 \\
RndG$_\text{lo}$ (random region, no added detail) & 71.73 & 69.63 \\
\midrule
Registered test (points) & Estimate [95\% CI] & Outcome \\
\midrule
Manipulation check: A0(L$\frac14$)$-$A0(L1) & $-4.19$ [$-8.90$, 0.00] & $p=0.066$; not met \\
\textbf{Primary} $\Delta_D$ & $\mathbf{+6.81}$ [2.09, 11.52] & $p=0.005$; supported \\
S1: $I$(L$\frac14$) & $+9.95$ [5.24, 15.18] & Holm $p<0.001$; supported \\
S2: $I$(L$\frac14$)$-I$(L1) & $+7.33$ [2.09, 12.57] & Holm $p=0.018$; supported \\
S3: recovery L1$-$L$\frac14$ (89.4\%$\to$63.5\%) & $+25.9$ [6.9, 44.6] & Holm $p=0.018$; supported \\
Negative control: RndG$-$RndG$_\text{lo}$ at L$\frac14$ & $-1.05$ [$-3.66$, 1.57] & not flagged \\
\quad change from L1 & $-0.52$ [$-3.14$, 2.09] & -- \\
\midrule
Descriptive: G$-$G$_\text{lo}$ at L1 / L$\frac14$ & $+2.09$ [$-0.52$, 4.71] / $+8.90$ [4.71, 13.61] & -- \\
Descriptive: G$_\text{lo}-$RndG$_\text{lo}$ at L1 / L$\frac14$ & $+21.99$ [15.18, 28.80] / $+17.28$ [10.99, 23.56] & -- \\
Sensitivity, without the 18 re-rendered items: $\Delta_D$ & $+6.94$ [1.73, 12.14] & same conclusions \\
\bottomrule
\end{tabular}}

\label{tab:e13}
\end{table*}

\paragraph{Results.} The primary is supported: degrading the overview raised the value of restored detail at the gold
region from $+2.09$ (n.s.) to $+8.90$, a change of $+6.81$ \ci{2.09}{11.52}. The change comes from the no-detail arm
(G$_\text{lo}$ 93.72$\to$86.91) while G is unchanged (95.81). Restored detail at a random region shows no detectable
benefit ($-1.05$ \ci{$-$3.66}{1.57}), which is not evidence of equivalence. S1--S3 are supported. Region without added
detail remains larger than added detail at L$\frac14$ ($+17.28$ vs.\ $+8.90$), and the recovery share falls from 89\% to
63\%. The registered manipulation check was not met ($-4.19$ \ci{$-$8.90}{0.00}, $p=0.066$), so a behavioural effect of
the degradation on overview-only accuracy is not established. Descriptively, A0 fell on attribute questions
(73.0$\to$66.1, 115 items) and not on relative-position questions (73.7$\to$73.7, 76 items). Without the 18 items whose
no-detail crops were re-rendered, every conclusion is unchanged. On unchanged inputs, E13's L1 reproduces the frozen E9
answers (99.4--100\% agreement per arm). E13 is compatible with a ceiling contribution to the small \vstar detail effect at
1\,MP. It does not establish a universal resolution threshold: it covers one model, one benchmark and one resampled
(blurred) degradation level, not natively low-resolution photographs.

\section{Published selectors: fairness}
\paragraph{Native.} HiDe's official code at its native setting (12.8\,MP budget, $\approx$4.4k input tokens on \vstar)
gives 93.2\% vs.\ 83.2\% for the original image alone; its exact composite moved rigidly to a random location gives
83.8\% (localization $+9.4$ \ci{4.7}{14.1}); the union crop with background kept gives 87.4\% (background removal
$+5.8$ \ci{1.6}{10.0}, with $\approx$10\% more tokens in the union crop). On HR-4K-300: localization $+7.0$
\ci{2.7}{11.7}, background removal $-1.3$ n.s.; the official code fails on 11 of 300 items (empty entity list), which
fall back to the original image.

\paragraph{Aligned (adapted implementation).} HiDe's attention localization runs on the same 1\,MP view the self-box
saw, its composite goes into the same 0.4\,MP slot, and every arm uses the ladder prompt and one Transformers engine,
which reproduces the vLLM ladder accuracies exactly (A0 73.3, SB 82.2, RndSB 73.8, G 95.3, RndG 71.2). Median token gap
between HiDe and self-box arms 0.1\% (maximum 1.9\%). Deployable comparisons: vs.\ original $+8.4$ \ci{3.7}{13.6},
localization $+5.8$ \ci{1.1}{10.5}, background removal $+2.6$ \ci{$-$1.0}{6.3}, vs.\ self-box $-0.5$
\ci{$-$6.8}{5.8}; oracle comparison: $-13.6$ \ci{$-$19.9}{$-$7.9} vs.\ the gold crop. HiDe's own prompt at the aligned
cap (not token-matched): 84.8\%. Native and aligned settings differ in resolution, tokens, prompt, engine and the box
used for comparison; we do not attribute their differences to any single factor. HiDe's paper reports its regions
$+9.4$ points above base-model-predicted boxes under its own protocol.

\paragraph{ViCrop.} The plain recipe (official code, Qwen2.5-VL with at most $256\cdot28^2$ pixels) does not localize on HR-Bench
(VC$-$RndVC $-0.2$, $+0.1$); the tiled variant (tiles $\le$1024\,px) localizes modestly ($+2.5$, $+4.9$) with n.s.\ net
gains.

\section{Agents}
\begin{table}[ht]
\centering\scriptsize\setlength{\tabcolsep}{2pt}
\caption{Robustness checks of Mini-o3 non-completion under official sampling, truthful tool labels, an extended
32-round budget, and exclusion of repeated-request runs.}
\resizebox{\linewidth}{!}{\input{tables/table4_minio3_alternatives}}

\end{table}

\begin{figure}[ht]
\centering
\includegraphics[width=\linewidth]{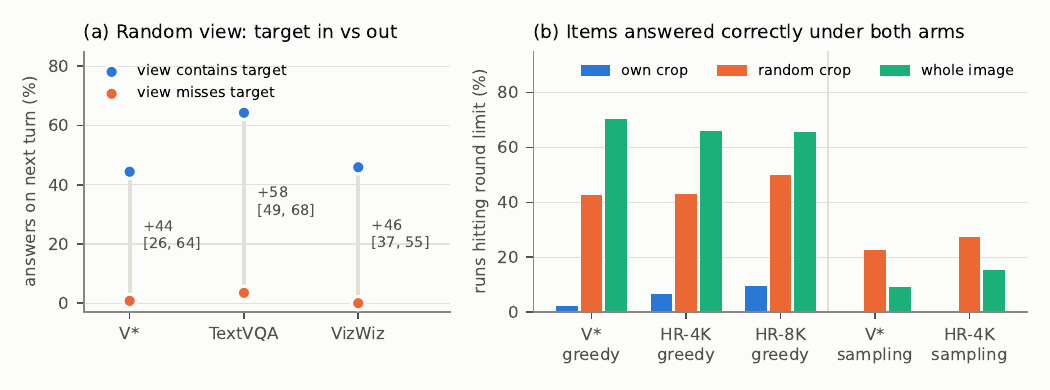}
\caption{Mini-o3: (a) next-turn answer rate after a random return that contains vs.\ misses the target; (b) round-limit
rate on items answered correctly at matched depth under both evidence types.}
\end{figure}

\paragraph{Joint test.} On items Mini-o3 answers correctly at matched depth under both its own and an irrelevant
return, irrelevant returns still raise the round-limit rate by $+36$ to $+69$ points on \vstar and HR-Bench and $+15$
to $+32$ on TextVQA and VizWiz (greedy), and by $+9$ to $+27$ under official sampling. Holm-corrected $p<10^{-4}$ for all 14 registered agent tests.

\paragraph{Comparison with CauAudit.} \Cref{tab:cauaudit} compares our protocol with
CauAudit~\cite{wang2026illusion}; none of the differences was tested experimentally. The target-absent subset is defined by the trajectory (no return happened to contain the target), so it
is descriptive.
\begin{table}[ht]
\centering\scriptsize\setlength{\tabcolsep}{2pt}
\caption{Mini-o3 on \vstar under random returns: CauAudit vs.\ ours. Clean accuracy agrees (87.8 vs.\ 87.4).}
\label{tab:cauaudit}
\begin{tabular}{p{0.26\linewidth}p{0.30\linewidth}p{0.34\linewidth}}
\toprule
Factor & CauAudit & Ours \\
\midrule
Random return & seeks non-overlap; minimum-overlap fallback & uniform, may contain target \\
Forced answer & instruction, sampled generation & answer tag pre-filled, greedy \\
Decoding & $T=1.0$ & greedy (released default); $T=1.0$ as a check \\
Stop at tool tag & no & yes (released configuration) \\
\midrule
\vstar accuracy / limit-hit / forced (\%) & 23.6 / 84.8 / 36.6 & 52.9 / 40.3 / 83.8 \\
Our target-absent subset (76 runs) & -- & 25.0 / 69.7 / 80.3 \\
Our runs under $T=1.0$ (2 seeds) & -- & 67.8 / 22.5 / 81.9 \\
\bottomrule
\end{tabular}

\end{table}

\paragraph{E11 (registered).} Pixel Reasoner and DeepEyes, native vs.\ 2\,MP first view, all cells re-run in one
session (reproducing the frozen runs on 97--100\% of items). Holm over 16 resolution and interaction tests (more
conservative than the registered 12): all $p=1.0$. No material change in calls ($|\Delta|\le0.01$), multi-call share
($\le$0.7 points), answer sensitivity or the next-answer contrast; accuracy at 2\,MP minus native: Pixel Reasoner \vstar
no tool $-5.8$ \ci{$-$10.5}{$-$1.0}, own crop $-5.8$ \ci{$-$11.0}{$-$0.5}; DeepEyes HR-4K-300 no tool $-5.0$
\ci{$-$10.3}{0.3}, own crop $-2.0$, random crop $-2.7$. DeepEyes' no-tool \vstar accuracy is 81.2\% (3 refusals scored
wrong).

\paragraph{E12 (registered).} Mini-o3, same-session 2\,MP reference vs.\ 1\,MP first view; arms A0, own, random and
TOOL@d0 (tool prompt, answer before any call). Holm over 8 decision tests. Primary: TS at 1\,MP $+34.4$
\ci{27.0}{42.3} (\vstar), $+35.0$ \ci{28.3}{41.7} (HR-4K-300) --- passed. P1 (calls $+0.25$): $+0.01$
\ci{$-$0.36}{0.37}, $+0.06$ \ci{$-$0.24}{0.37} --- failed. P2 (tool effect $+3$): $+1.6$ \ci{$-$5.2}{8.4}, $-2.0$
\ci{$-$7.7}{3.7}; prompt-matched $-2.1$, $-2.3$ --- failed. P3 ($\Delta$NCL $\ge10$): $+22.5$, $+20.0$ --- passed. Call
distribution at 2/1\,MP on \vstar (0/1/2/3/4+ calls, \%): 14/33/29/13/12 and 15/36/27/9/13. The 2\,MP reference
matches the frozen runs in aggregate (own crop 86.4 vs.\ 87.4) with 81--95\% item-level agreement.

\section{Cost of the protocol}
Measured on our logs. Base models (Qwen2.5-VL, \vstar): one-image pass $\approx$1.3k tokens, two-image pass
$\approx$1.8k. A random relocation and a no-added-detail arm add two two-image passes; adding the random-region
no-detail arm, a no-tool baseline and the self-box (locate + answer) brings the total to $\approx$7 extra passes,
$\approx$6.4$\times$ the method's own answering tokens. Agents (model generations per run, own vs.\ random arm):
Mini-o3 3.07 vs.\ 7.83 (\vstar), 3.29 vs.\ 7.46 (HR-4K), 1.95 vs.\ 3.83 (TextVQA), 2.29 vs.\ 3.22 (VizWiz); Pixel
Reasoner and DeepEyes 1.00--1.02$\times$. Wall-clock in the same session (Mini-o3, HR-4K-300): own 12.6\,min, random
68.5\,min, no tool 4.8\,min.

\section{Prior practice}
\begin{table}[ht]
\centering\scriptsize\setlength{\tabcolsep}{2pt}
\caption{Controls reported in the evaluated methods' own papers, from a full-text search and reading of their
experimental sections. ``Turns'': Mini-o3 reports turn distributions and turns per pixel budget. HiDe varies upscaling
of the whole image. Third-party audits report corrupted returns~\cite{zhao2026learning,peng2026should,wang2026illusion}.}
\resizebox{\linewidth}{!}{\begin{tabular}{lccccc}
\toprule
 & ViCrop & HiDe & DeepEyes & Pixel R. & Mini-o3 \\
\midrule
Random relocation of own crop & -- & -- & -- & -- & -- \\
Token-matched no-added-detail arm & -- & -- & -- & -- & -- \\
Model-predicted box baseline & -- & yes & n/a & n/a & n/a \\
Natural-image benchmark & yes & yes & yes & yes & yes \\
Same-photo re-ask & -- & -- & -- & -- & -- \\
Completion / forcing reported & n/a & n/a & -- & -- & turns \\
Randomized or corrupted returns & n/a & n/a & -- & -- & -- \\
First-view budget varied & -- & upscale & -- & -- & yes \\
\bottomrule
\end{tabular}}

\end{table}

\section{Reproducibility}
\label{sec:repro}
The anonymized code package contains the evaluation code (base-model ladder, agent runners with swappable returns and
a first-view budget flag, published-selector wrappers), all analysis and figure scripts, the item lists, the derived
reports, the dated registration log and the compressed per-call logs of every reported run (11\,MB). A self-contained
script (standard library and numpy only) re-derives the E9 region, detail, interaction and recovery estimates and the
TextVQA answer-versus-stopping contrasts from the logs; its point estimates match the paper exactly and its
independently resampled CIs agree to within about 1 point. Frozen result files are identified by SHA-256 digests,
and the post-freeze extensions E11, E12 and E13 have their own digest records. For E13 the package also holds the registered
protocol (both versions), the hash seals, the CPU preflight checks and the read-only E9 token audit.

\section{Reproducing the controls}
\label{sec:howto}
All commands run from the root of the code package. Steps 1--2 use only the package and a CPU; steps 3--7 run new
inference and need a GPU, the public model checkpoints (downloaded from their hubs) and the original benchmark images.

\begingroup\raggedright
\paragraph{CPU only: the paper's numbers from the shipped logs.}
\begin{enumerate}
\item \texttt{pip install -r requirements.txt}, then \texttt{tar -xJf logs.tar.xz}.
\item \texttt{python verify/verify\_main\_results.py --root .} re-derives the E9 estimates and the TextVQA
contrasts with the standard library and numpy. \texttt{scripts/agent\_diagnostics.py}, \texttt{followups\_report.py},
\texttt{detail\_report.py}, \texttt{e9\_recovery.py}, \texttt{e11\_report.py}, \texttt{e12\_report.py} and
\texttt{make\_tables.py} rebuild the derived reports and tables from the logs; \texttt{e13\_report.py} and
\texttt{e13\_descriptive.py} reproduce E13, and \texttt{runs/ext\_e13/e9\_token\_audit/} the token audit.
\end{enumerate}

\paragraph{GPU inference: new runs.}
\begin{enumerate}\setcounter{enumi}{2}
\item \emph{Data and models.} Place the original images under \texttt{data/raw/<dataset>/} (\vstar, HR-Bench,
TextVQA with TextOCR, VizWiz-VQA-Grounding); the shipped item lists in \texttt{data/items/} refer to them, and
\texttt{scripts/prepare\_vstar.py}, \texttt{prepare\_hrbench.py} and \texttt{prepare\_textvqa.py} rebuild those lists from the original releases.
\texttt{configs/models.json} names the public checkpoints. A new model needs \texttt{full\_pixels},
\texttt{crop\_pixels}, \texttt{patch\_multiple}, \texttt{box\_convention} and, if it has its own grounding
prompt, \texttt{locate\_template}.
\item \emph{Ladder and self-box.} \texttt{python -m zoomdecomp.run --model M --items data/items/vstar.jsonl --out
runs/main --framings fresh} runs A0, the locate call and the default two-image arms.
\item \emph{Region vs.\ added detail.} The same command with \texttt{--out runs/detail --arms
G,\allowbreak G\_lo,\allowbreak RndG,\allowbreak RndG\_lo,\allowbreak SB,\allowbreak SB\_lo,\allowbreak RndSB,\allowbreak RndSB\_lo}; then \texttt{scripts/detail\_report.py} and
\texttt{scripts/e9\_recovery.py}. For a published selector, \texttt{--method NAME=boxes.jsonl} (one
\texttt{\{"item\_id", "box"\}} per line, in source pixels) adds arms NAME and RndNAME, and
\texttt{NAME\_lo,RndNAME\_lo} in \texttt{--arms} add its no-detail pair; add its four arms to
\texttt{CONTRASTS} in \texttt{detail\_report.py}.
\item \emph{Agents.} \texttt{python -m zoomdecomp.methods.minio3 --items \ldots{} --arms A0,MO3,RndMO3}, and
likewise \texttt{pixelreasoner} (\texttt{A0,PR,RndPR}) and \texttt{deepeyes} (\texttt{A0,DE,RndDE}), each with
\texttt{--model-path} set to the checkpoint; matched depth: \texttt{zoomdecomp.methods.minio3\_followups --arms
MO3@dk,\allowbreak RndMO3@dk}. Then \texttt{scripts/followups\_report.py} and \texttt{scripts/agent\_diagnostics.py} (a new
agent needs a row in its \texttt{AGENTS} list).
\item \emph{First-view budget.} Add \texttt{--first-view-max-pixels N} to an agent runner; only the first view's
pixel budget changes.
\item \emph{E13.} \texttt{python -m zoomdecomp.run --model qwen25vl7b --items data/items/vstar.jsonl --framings
fresh --arms A0,\allowbreak G,\allowbreak G\_lo,\allowbreak RndG,\allowbreak RndG\_lo --lo-match-pair}, once as is (L1) and once
with \texttt{--full-info-pixels 250000} (L$\frac14$); both options are off by default.
\end{enumerate}
\endgroup
Report the five items of the main paper's discussion with image-clustered paired bootstrap CIs (10{,}000 resamples)
and state that random arms use one placement per item or call.

\section{Limitations}
All agents are 7B models built on Qwen2.5-VL and differ in prompts, tool formats, coordinates and caps besides first
view; we describe behaviour under each official protocol. Conclusions about first-view budgets hold only for the
budgets tested (Mini-o3's own ablation reports more turns at 0.5\,MP and one turn at 12\,MP). TS is approximately
randomized (decoding nondeterminism) and its gold-based variant is identified only within propensity strata. Forced
answers, and hence $\mathrm{Acc}^f$, NCL and AS but not completion or TS, depend on the forcing mechanism; we
used one forcing scheme. Random arms use one placement per item or call, and we did not test stability across
placement seeds. Gold boxes exist only for \vstar, TextVQA and VizWiz; HR-Bench detail effects
rest on the model's own box. Published-selector comparisons use one base model. E13 covers one model, one benchmark and one resampled degradation
level, and its manipulation check was not met. Gemma~4 uses 300-item subsets on three
benchmarks (HR-4K, HR-8K, and VizWiz). Exploratory analyses were run on data already inspected.

%% file: tables/table4_minio3_alternatives.tex
\begin{tabular}{llccc}
\toprule
Check & Bench & Own & Random & Whole \\
\midrule
Round-limit \%, greedy & V* & 4.2 & 40.3 & 63.9 \\
Round-limit \%, sampling (T=1, 2 seeds) & V* & 1.3 & 22.5 & 11.3 \\
Round-limit \%, truthful labels & V* & -- & 43.5 & 75.4 \\
Round-limit \%, greedy & HR-4K-300 & 6.3 & 36.7 & 51.3 \\
Round-limit \%, sampling (T=1, 2 seeds) & HR-4K-300 & 0.8 & 23.0 & 14.8 \\
Round-limit \%, truthful labels & HR-4K-300 & -- & 36.7 & 67.3 \\
Unanswered at 12 rounds that answer by 32 & V* & 0/12 & 24/79 & 0/121 \\
Unanswered at 12 rounds that answer by 32 & HR-4K-300 & 0/29 & 25/108 & 0/156 \\
Round-limit \% among runs with no repeated call & V* & 0.0 & 4.7 & 37.4 \\
Round-limit \% among runs with no repeated call & HR-4K & 2.7 & 9.0 & 26.2 \\
Round-limit \% among runs with no repeated call & HR-8K & 3.2 & 11.8 & 21.5 \\
\bottomrule
\end{tabular}

%% file: main.bbl
\begin{thebibliography}{27}
\providecommand{\natexlab}[1]{#1}
\providecommand{\url}[1]{\texttt{#1}}
\expandafter\ifx\csname urlstyle\endcsname\relax
  \providecommand{\doi}[1]{doi: #1}\else
  \providecommand{\doi}{doi: \begingroup \urlstyle{rm}\Url}\fi

\bibitem[Bai et~al.(2025{\natexlab{a}})Bai, Cai, Chen, Chen, Chen, Cheng, Deng,
  Ding, Gao, Ge, et~al.]{bai2025qwen3}
Shuai Bai, Yuxuan Cai, Ruizhe Chen, Keqin Chen, Xionghui Chen, Zesen Cheng,
  Lianghao Deng, Wei Ding, Chang Gao, Chunjiang Ge, et~al.
\newblock Qwen3-vl technical report.
\newblock \emph{arXiv preprint arXiv:2511.21631}, 2025{\natexlab{a}}.

\bibitem[Bai et~al.(2025{\natexlab{b}})Bai, Chen, Liu, Wang, Ge, Song, Dang,
  Wang, Wang, Tang, Zhong, Zhu, Yang, Li, Wan, Wang, Ding, Fu, Xu, Ye, Zhang,
  Xie, Cheng, Zhang, Yang, Xu, and Lin]{bai2025qwen25vltechnicalreport}
Shuai Bai, Keqin Chen, Xuejing Liu, Jialin Wang, Wenbin Ge, Sibo Song, Kai
  Dang, Peng Wang, Shijie Wang, Jun Tang, Humen Zhong, Yuanzhi Zhu, Mingkun
  Yang, Zhaohai Li, Jianqiang Wan, Pengfei Wang, Wei Ding, Zheren Fu, Yiheng
  Xu, Jiabo Ye, Xi Zhang, Tianbao Xie, Zesen Cheng, Hang Zhang, Zhibo Yang,
  Haiyang Xu, and Junyang Lin.
\newblock Qwen2.5-vl technical report, 2025{\natexlab{b}}.

\bibitem[Chen et~al.(2022)Chen, Anjum, and Gurari]{chen2022grounding}
Chongyan Chen, Samreen Anjum, and Danna Gurari.
\newblock Grounding answers for visual questions asked by visually impaired
  people.
\newblock In \emph{2022 IEEE/CVF Conference on Computer Vision and Pattern
  Recognition (CVPR)}, pages 19076--19085. IEEE, 2022.

\bibitem[Fan et~al.(2025)Fan, Chen, Yang, Yap, Qureshi, Dou, Yap, and
  Shah]{fan2025test}
Xinqi Fan, Xueli Chen, Luoxiao Yang, Chuin~Hong Yap, Rizwan Qureshi, Qi Dou,
  Moi~Hoon Yap, and Mubarak Shah.
\newblock Test-time retrieval-augmented adaptation for vision-language models.
\newblock In \emph{2025 IEEE/CVF International Conference on Computer Vision
  (ICCV)}, pages 8810--8819. IEEE, 2025.

\bibitem[Gurari et~al.(2018)Gurari, Li, Stangl, Guo, Lin, Grauman, Luo, and
  Bigham]{gurari2018vizwiz}
Danna Gurari, Qing Li, Abigale~J Stangl, Anhong Guo, Chi Lin, Kristen Grauman,
  Jiebo Luo, and Jeffrey~P Bigham.
\newblock Vizwiz grand challenge: Answering visual questions from blind people.
\newblock In \emph{2018 IEEE/CVF Conference on Computer Vision and Pattern
  Recognition}, pages 3608--3617. IEEE, 2018.

\bibitem[Helm and Gurevych(2026)]{helm2026learning}
Falko Helm and Iryna Gurevych.
\newblock Learning to zoom efficiently with a contrastive curriculum.
\newblock In \emph{Proceedings of the 2026 Conference on Empirical Methods in
  Natural Language Processing}, pages 862--884, 2026.

\bibitem[Khayatkhoei et~al.(2025)Khayatkhoei, Chhikara, Ilievski,
  et~al.]{khayatkhoei2025mllms}
Mahyar Khayatkhoei, Prateek Chhikara, Filip Ilievski, et~al.
\newblock Mllms know where to look: Training-free perception of small visual
  details with multimodal llms.
\newblock In \emph{International Conference on Learning Representations}, pages
  68194--68213, 2025.

\bibitem[Kim et~al.(2026)Kim, Tan, and Kim]{kim2026diversity}
Dong-Hee Kim, Reuben Tan, and Donghyun Kim.
\newblock Diversity over frequency: Rethinking tool use in visual
  chain-of-thought agents.
\newblock \emph{arXiv preprint arXiv:2606.00096}, 2026.

\bibitem[Lai et~al.(2026)Lai, Li, Li, Liu, Li, and Zhao]{lai2026mini}
Xin Lai, Junyi Li, Wei Li, Tao Liu, Tianjian Li, and Hengshuang Zhao.
\newblock Mini-o3: Scaling up reasoning patterns and interaction turns for
  visual search.
\newblock In \emph{International Conference on Learning Representations}, pages
  76722--76746, 2026.

\bibitem[Liu et~al.(2025{\natexlab{a}})Liu, Hu, Zou, Wu, Xu, and
  Zheng]{liu2025hide}
Xianjie Liu, Yiman Hu, Yixiong Zou, Liang Wu, Jian Xu, and Bo Zheng.
\newblock Hide: Rethinking the zoom-in method in high resolution mllms via
  hierarchical decoupling.
\newblock \emph{arXiv preprint arXiv:2510.00054}, 2025{\natexlab{a}}.

\bibitem[Liu et~al.(2025{\natexlab{b}})Liu, Pan, She, Gao, and
  Xia]{liu2025faithfulness}
Zujing Liu, Junwen Pan, Qi She, Yuan Gao, and Guisong Xia.
\newblock On the faithfulness of visual thinking: Measurement and enhancement.
\newblock \emph{arXiv preprint arXiv:2510.23482}, 2025{\natexlab{b}}.

\bibitem[Ma et~al.(2026)Ma, Zhang, Li, Du, Shen, and Liu]{ma2026does}
Yan Ma, Weiyu Zhang, Tianle Li, Linge Du, Xuyang Shen, and Pengfei Liu.
\newblock What does vision tool-use reinforcement learning really learn?
  disentangling tool-induced and intrinsic effects for crop-and-zoom.
\newblock \emph{arXiv preprint arXiv:2602.01334}, 2026.

\bibitem[Peng et~al.(2026)Peng, Liu, He, Wang, Qi, and Liu]{peng2026should}
Kunyu Peng, Junming Liu, Ruiqi He, Qingzhuo Wang, Jianzhong Qi, and Xianhui
  Liu.
\newblock When should a vlm look? paying only for visual calls that were needed
  and used.
\newblock \emph{arXiv preprint arXiv:2609.22910}, 2026.

\bibitem[Sathish et~al.(2026)Sathish, Ranjan, Zhu, Dhua, and
  Gray]{sathish2026eliciting}
Vishwas Sathish, Viresh Ranjan, Xinliang Zhu, Arnab Dhua, and Douglas Gray.
\newblock Eliciting self-verification in multimodal reasoning agents with
  reinforcement learning.
\newblock In \emph{European Conference on Computer Vision}, pages 384--401.
  Springer, 2026.

\bibitem[Shao et~al.(2026)Shao, Yang, Liao, Shen, Yang, and
  Xu]{shao2026thinking}
Jiahao Shao, Yuanbo Yang, Yiyi Liao, Yujun Shen, Ceyuan Yang, and Yinghao Xu.
\newblock Thinking with tools, not with pixels: Tool calls as text scaffolds
  for visual reasoning.
\newblock \emph{arXiv preprint arXiv:2608.09682}, 2026.

\bibitem[Shen et~al.(2025)Shen, Zhao, Zhao, Xu, Zhang, Zhu, and
  Yin]{shen2025zoomeye}
Haozhan Shen, Kangjia Zhao, Tiancheng Zhao, Ruochen Xu, Zilun Zhang, Mingwei
  Zhu, and Jianwei Yin.
\newblock Zoomeye: Enhancing multimodal llms with human-like zooming
  capabilities through tree-based image exploration.
\newblock In \emph{Proceedings of the 2025 Conference on Empirical Methods in
  Natural Language Processing}, pages 6613--6629, 2025.

\bibitem[Singh et~al.(2019)Singh, Natarajan, Shah, Jiang, Chen, Batra, Parikh,
  and Rohrbach]{singh2019towards}
Amanpreet Singh, Vivek Natarajan, Meet Shah, Yu Jiang, Xinlei Chen, Dhruv
  Batra, Devi Parikh, and Marcus Rohrbach.
\newblock Towards vqa models that can read.
\newblock In \emph{2019 IEEE/CVF Conference on Computer Vision and Pattern
  Recognition (CVPR)}, pages 8309--8318. IEEE, 2019.

\bibitem[Singh et~al.(2021)Singh, Pang, Toh, Huang, Galuba, and
  Hassner]{singh2021textocr}
Amanpreet Singh, Guan Pang, Mandy Toh, Jing Huang, Wojciech Galuba, and Tal
  Hassner.
\newblock Textocr: Towards large-scale end-to-end reasoning for
  arbitrary-shaped scene text.
\newblock \emph{arXiv preprint arXiv:2105.05486}, 2021.

\bibitem[Su et~al.(2026)Su, Wang, Ren, Lin, and Chen]{su2026pixel}
Alex Su, Haozhe Wang, Weiming Ren, Fangzhen Lin, and Wenhu Chen.
\newblock Pixel reasoner: Incentivizing pixel space reasoning via
  curiosity-driven reinforcement learning.
\newblock \emph{Advances in Neural Information Processing Systems},
  38:\penalty0 8222--8251, 2026.

\bibitem[Team et~al.(2026)Team, Abd, Aggarwal, Algayres, Andreev, Bachem,
  Ballantyne, Brick, C{\u{a}}rbune, Casbon, et~al.]{team2026gemma}
Gemma Team, Sherif~El Abd, Vaibhav Aggarwal, Robin Algayres, Alek Andreev,
  Olivier Bachem, Ian Ballantyne, Cormac Brick, Victor C{\u{a}}rbune, Michelle
  Casbon, et~al.
\newblock Gemma 4 technical report.
\newblock \emph{arXiv preprint arXiv:2607.02770}, 2026.

\bibitem[Wang et~al.(2025)Wang, Ding, Zeng, Zhou, Shen, Luo, Yu, and
  Tao]{wang2025divide}
Wenbin Wang, Liang Ding, Minyan Zeng, Xiabin Zhou, Li Shen, Yong Luo, Wei Yu,
  and Dacheng Tao.
\newblock Divide, conquer and combine: A training-free framework for
  high-resolution image perception in multimodal large language models.
\newblock In \emph{Proceedings of the AAAI Conference on Artificial
  Intelligence}, pages 7907--7915, 2025.

\bibitem[Wang et~al.(2026)Wang, Peng, Wei, and Lu]{wang2026illusion}
Zhiheng Wang, Bo Peng, Lai Wei, and Chaochao Lu.
\newblock The illusion of visual tool-use: A causal audit of thinking with
  images.
\newblock In \emph{Findings of the Association for Computational Linguistics:
  EMNLP 2026}, pages 15298--15318, 2026.

\bibitem[Wu and Xie(2024)]{wu2024v}
Penghao Wu and Saining Xie.
\newblock V*: Guided visual search as a core mechanism in multimodal llms.
\newblock In \emph{2024 IEEE/CVF Conference on Computer Vision and Pattern
  Recognition (CVPR)}, pages 13084--13094. IEEE, 2024.

\bibitem[Zhang et~al.(2025)Zhang, Gao, Zhang, Li, Zhang, Liu, Yuan, Wu, Jia,
  Zhu, et~al.]{zhang2025adaptive}
Xintong Zhang, Zhi Gao, Bofei Zhang, Pengxiang Li, Xiaowen Zhang, Yang Liu, Tao
  Yuan, Yuwei Wu, Yunde Jia, Song-Chun Zhu, et~al.
\newblock Adaptive chain-of-focus reasoning via dynamic visual search and
  zooming for efficient vlms.
\newblock \emph{arXiv preprint arXiv:2505.15436}, 2025.

\bibitem[Zhao et~al.(2026)Zhao, Tan, Sheng, Chen, Liu, Wu, Gong, Chu, and
  Yu]{zhao2026learning}
Xuanpu Zhao, Zhentao Tan, Dianmo Sheng, Tianxiang Chen, Yao Liu, Yue Wu, Tao
  Gong, Qi Chu, and Nenghai Yu.
\newblock Learning to focus and precise cropping: A reinforcement learning
  framework with information gaps and grounding loss for mllms.
\newblock \emph{arXiv preprint arXiv:2603.27494}, 2026.

\bibitem[Zheng et~al.(2026)Zheng, Yang, Hong, Zhao, Xu, Yang, and
  Shen]{zheng2026deepeyes}
Ziwei Zheng, Minghao Yang, Jack Hong, Chenxiao Zhao, Guohai Xu, Le Yang, and
  Chao Shen.
\newblock Deepeyes: Incentivizing" thinking with images" via reinforcement
  learning.
\newblock In \emph{International Conference on Learning Representations}, pages
  126775--126798, 2026.

\bibitem[Zhu et~al.(2025)Zhu, Wang, Chen, Liu, Ye, Gu, Tian, Duan, Su, Shao,
  et~al.]{zhu2025internvl3}
Jinguo Zhu, Weiyun Wang, Zhe Chen, Zhaoyang Liu, Shenglong Ye, Lixin Gu, Hao
  Tian, Yuchen Duan, Weijie Su, Jie Shao, et~al.
\newblock Internvl3: Exploring advanced training and test-time recipes for
  open-source multimodal models.
\newblock \emph{arXiv preprint arXiv:2504.10479}, 2025.

\end{thebibliography}
